\documentclass[11pt]{article}

\usepackage[preprint]{acl}

\usepackage{times}
\usepackage{latexsym}

\usepackage[T1]{fontenc}

\usepackage[utf8]{inputenc}
\usepackage{microtype}
\usepackage{inconsolata}

\usepackage{graphicx}
\usepackage{booktabs}   
\usepackage{multirow}   
\usepackage{amssymb}    

\usepackage{algorithm}
\usepackage{algpseudocode}

\usepackage{tcolorbox}
\tcbuselibrary{breakable}

\usepackage{xcolor}

\usepackage{amsmath}
\usepackage{subcaption}

\newtcolorbox{promptbox}[1]{
    colback=gray!3,
    colframe=black!70,
    fonttitle=\footnotesize\textmd,
    title=#1,
    boxrule=0.5pt,
    arc=2pt,
    left=5pt,
    right=5pt,
    top=4pt,
    bottom=4pt,
    fontupper=\footnotesize\ttfamily\linespread{0.95}\selectfont,
}

\usepackage{tabularx}
\usepackage[table]{xcolor}
\newcommand{\dt}[1]{\,\textcolor{red}{\footnotesize$\uparrow$#1}}
\newcommand{\sd}[1]{\,{\tiny$\pm$#1}}

\title{Improving LLM-Based Hierarchical Text Classification via\\
Class Profiling and Disambiguation}

\author{
  Jaehyeong Jeon$^*$ \quad Seunghyun Lee$^{*\dagger}$ \\
  Socra AI \\
  \texttt{\{jaehyeong.jeon, seunghyun.lee\}@socra.ai} \\
  \vspace{1.5mm}
  {\footnotesize $^*$Equal contribution \quad $^\dagger$Corresponding author}
}

\author{
  Jaehyeong Jeon\thanks{Equal contribution. $^{\dagger}$Corresponding author.},
  Seunghyun Lee\footnotemark[1]\footnotemark[2] \\
  Socra AI \\
  \texttt{\{jaehyeong.jeon,seunghyun.lee\}@socra.ai}
}

\begin{document}
\maketitle

\begin{abstract}
Hierarchical Text Classification (HTC) provides an interpretable, human-aligned framework for organizing large-scale data into structured taxonomies. 
While recent LLM-based zero-shot approaches offer flexibility, relying solely on taxonomy semantics fails to capture the nuanced criteria that distinguish fine-grained classes. 
In this work, we propose \textbf{H}ierarchical Text Classification via \textbf{C}lass \textbf{P}rofiling and \textbf{D}isambiguation (\textbf{HCPD}), a framework that grounds LLM inference in class knowledge extracted from a small set of grounding documents, without any parameter updates. 
Specifically, HCPD first builds taxonomy-wide class profiles, and derives pairwise disambiguation rules for systematically confused classes. 
During inference, HCPD performs top-down inference with a final confusion-aware refinement step. Code and resources are available at \url{https://github.com/JeonJaeHyeong/HCPD}.
\end{abstract}

\section{Introduction}
Hierarchical text classification (HTC), the task of assigning documents to precise labels within a predefined taxonomy, provides an important framework for organizing large-scale data into structured, human-aligned label hierarchies \citep{banerjee2019hierarchical, zhou2020hierarchy}. 
Despite this structure, the task remains inherently difficult, as models must make fine-grained distinctions between labels that are often semantically adjacent.

Supervised methods learn the criteria that distinguish fine-grained classes from labeled documents \citep{zhou2020hierarchy, wang2022hpt}. However, they require large amounts of labeled data, which is costly to annotate across a large taxonomy. 
To reduce this burden, few-shot methods learn from a few documents per class \citep{ji2023hierarchical, chen2024retrieval}. Even so, they still rely on parameter updates, which limits interpretability and requires retraining whenever the taxonomy changes.

\begin{figure*}[t]
    \centering
    \includegraphics[width=\linewidth]{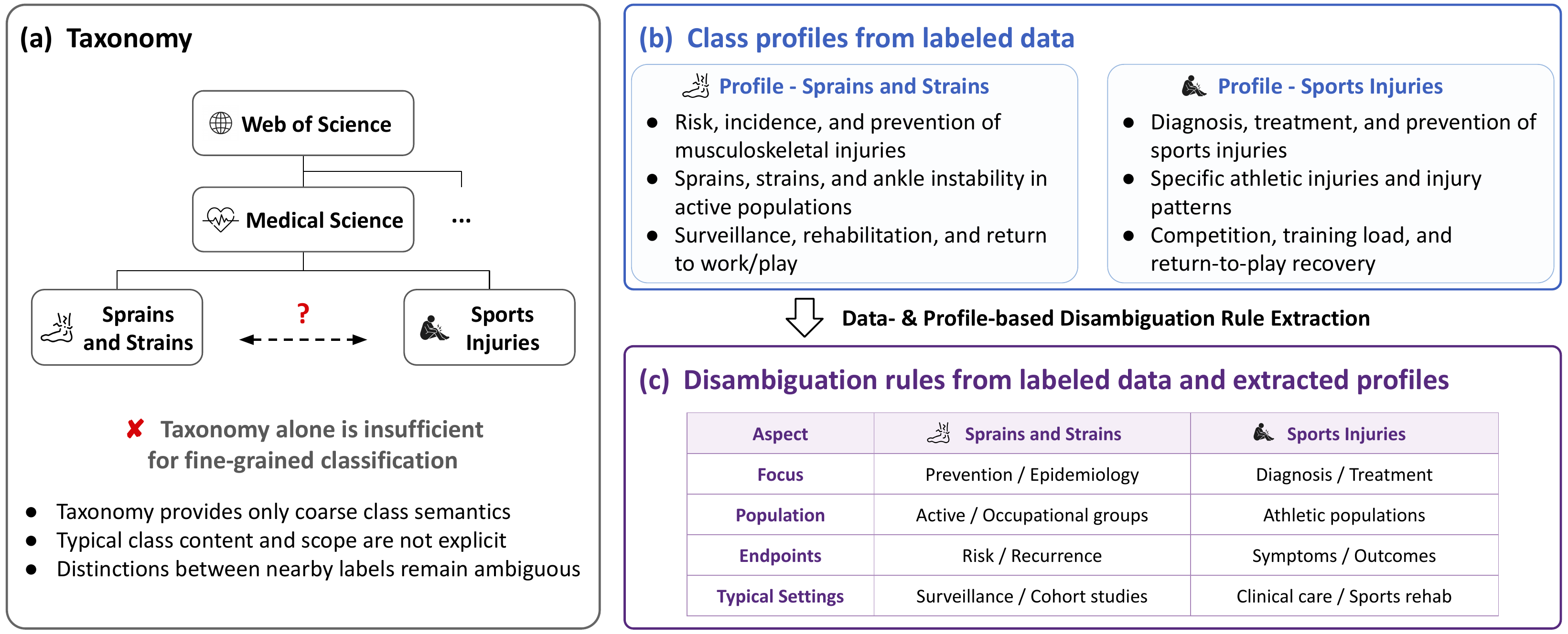}
    \caption{Motivation for HCPD. (a) Taxonomy semantics alone are insufficient for fine-grained hierarchical classification. (b) Data-driven class profiles expose typical class content and scope. (c) Contrastive disambiguation rules make subtle boundaries between confusion-prone neighboring classes explicit.}
    \label{fig:intro}
\end{figure*}

To avoid this, recent work turns to LLM-based approaches, most of which are zero-shot and classify documents without labeled data or training \citep{bhambhoria2023simple, paletto2024label, tabatabaei2025can}. While these approaches offer domain-agnostic application, they rely solely on taxonomy semantics, which often fail to capture the nuanced criteria of fine-grained classes.
For instance, paths like \textit{medical science $\rightarrow$ sprains and strains} represent document distributions much more subtle than their surface forms suggest, leaving zero-shot methods prone to misclassifying semantically overlapping leaf nodes (see Figure~\ref{fig:intro}).

We argue that an LLM can recover this missing information on its own from a small set of grounding examples. Even a few documents per class obtained via simple random sampling can reveal both what a class typically contains and how it differs from nearby alternatives. Distilled into explicit textual criteria, this evidence can then guide classification directly, allowing the LLM alone to perform HTC without any parameter update. Since these criteria are textual, they are also human-readable.


Building on this, we propose \textbf{H}ierarchical text classification via \textbf{C}lass \textbf{P}rofiling and \textbf{D}isambiguation (\textbf{HCPD}), which builds class profiles and pairwise disambiguation rules offline from a few labeled documents per class, then classifies each document top-down and refines the prediction with the rules of its most confusable classes.

We evaluate HCPD on three hierarchical text classification benchmarks: Web of Science (WOS)~\citep{kowsari2017hdltex}, DBpedia~\citep{lehmann2015dbpedia}, and Amazon~\citep{mcauley2013hidden}, using both GPT-5.4-mini and Qwen2.5-32B-Instruct. 
We show that HCPD consistently outperforms zero-shot baselines and also outperforms few-shot prompting with the same documents. 

Our contributions are summarized as follows:
\begin{itemize}
    \item We propose HCPD, an LLM-based HTC framework grounded in explicit criteria from a few labeled documents per class.
    \item We design a two-stage pipeline that builds class profiles and disambiguation rules offline for top-down inference.
    \item Extensive experiments on three benchmarks show that HCPD consistently outperforms zero-shot baselines and also outperforms few-shot prompting.
\end{itemize}

\section{Related Work}
\label{sec:related_work}

\subsection{Supervised HTC}
Traditional Hierarchical Text Classification (HTC) research has focused on supervised methods that encode taxonomic structure into model architectures or parameters \citep{banerjee2019hierarchical, zhou2020hierarchy, xu2021hierarchical, shen2021taxoclass, chen2021hierarchy, wang2022hpt}. Some of these methods further separate semantically close sibling labels with contrastive learning \citep{wang2022incorporating, zhou2025novel}. However, they suffer from schema rigidity, requiring fixed taxonomies, extensive labeled data, and parameter updates.

To reduce annotation cost, few-shot HTC methods train with only a handful of documents per label path. HierVerb \citep{ji2023hierarchical} prompt-tunes a BERT model, and \citet{chen2024retrieval} train a BERT-based retriever for an LLM. 
Even so, they still update model parameters, and their performance rests on the trained BERT model rather than on the LLM's own ability to classify.

\begin{figure*}[t!]
    \centering
    
    \begin{subfigure}{0.49\textwidth}
        \centering
        \includegraphics[width=0.92\linewidth]{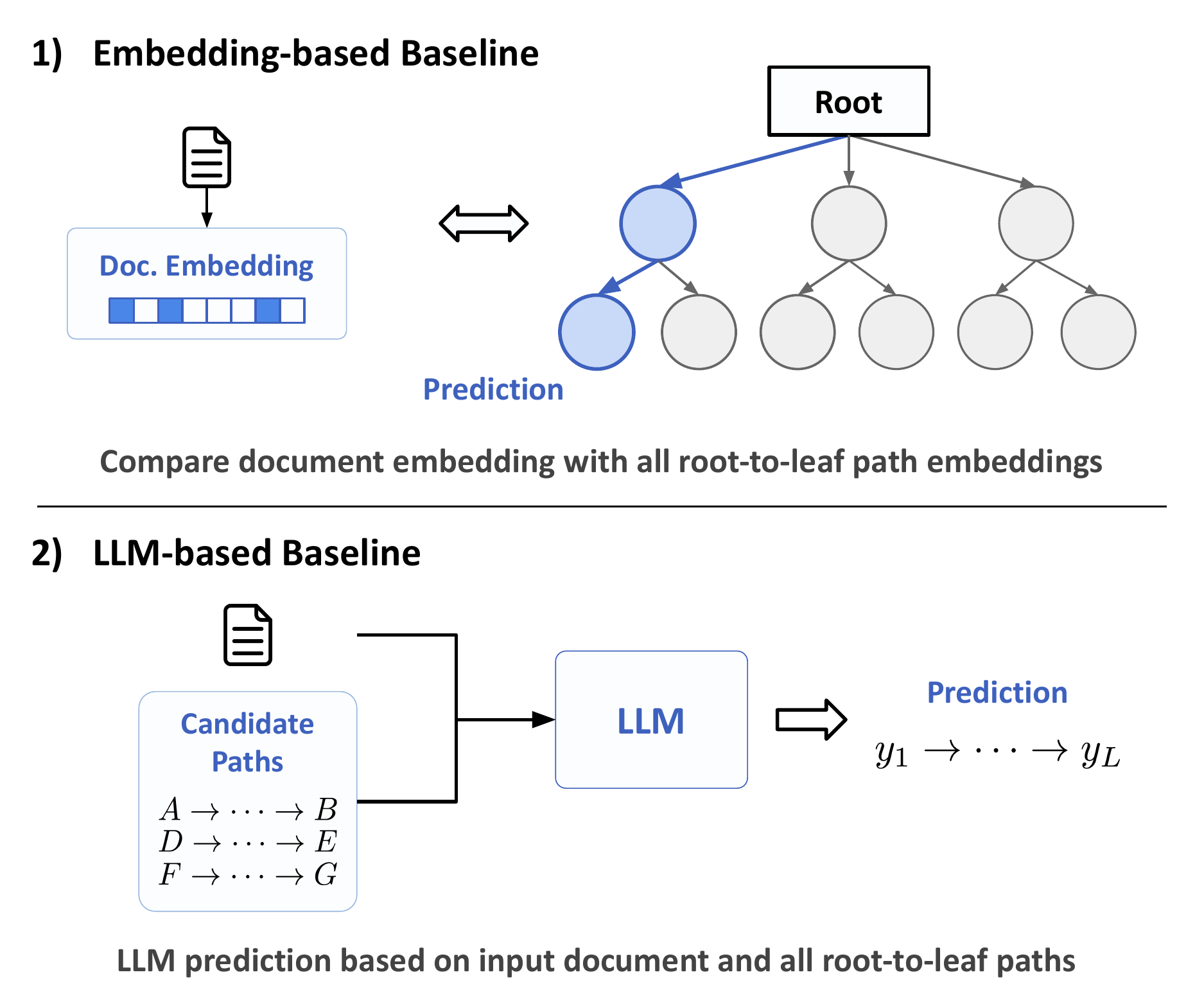} 
        \caption{Taxonomy-only classification baselines.}
        \label{fig:observation_baselines}
    \end{subfigure}\hfill
    \begin{subfigure}{0.49\textwidth}
        \centering
        \includegraphics[width=0.97\linewidth]{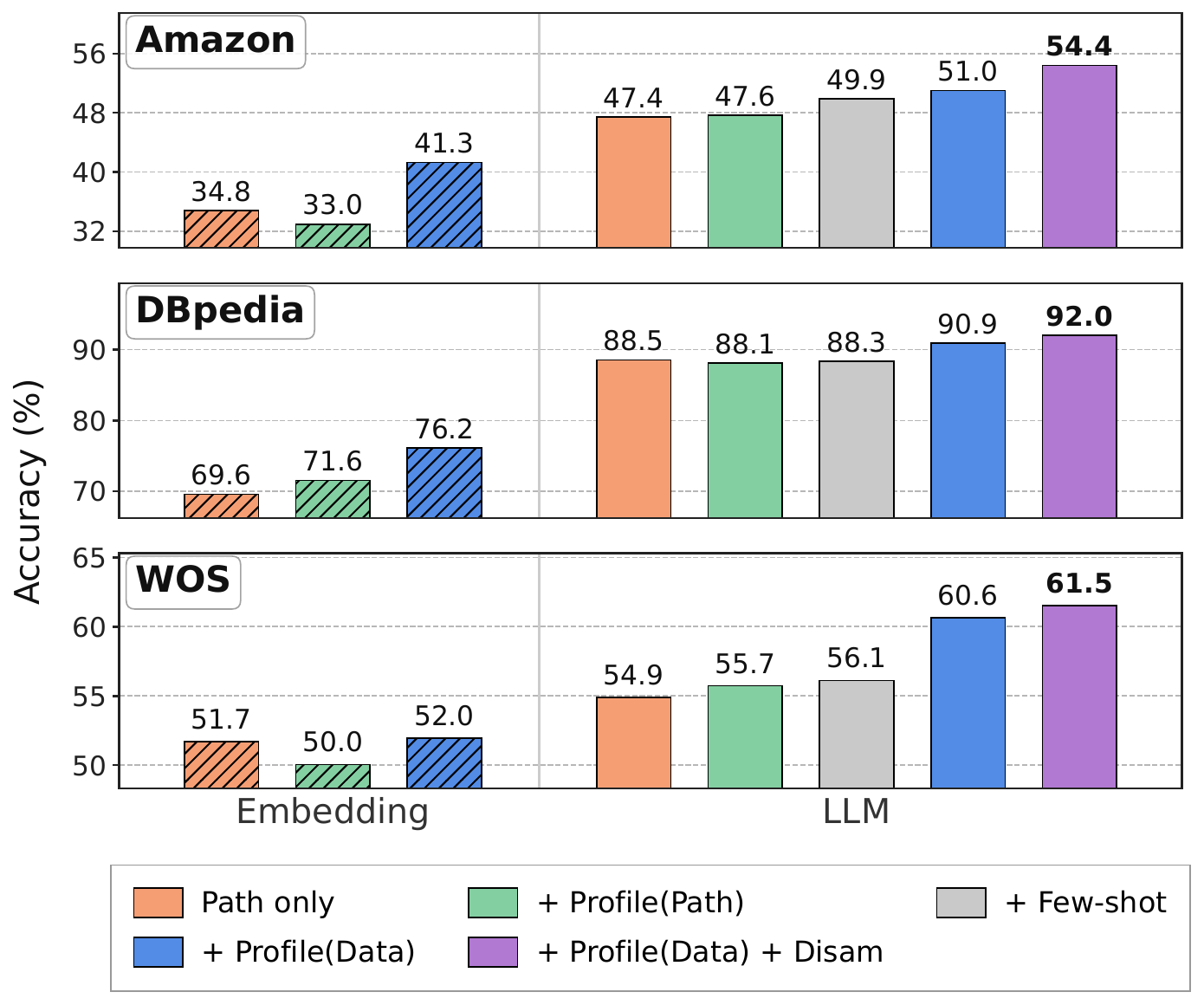}
        \caption{Performance comparison of evaluated methods.}
        \label{fig:observation_plots}
    \end{subfigure}
    
    \caption{Overview of motivating experiments. (a) Illustration of the two taxonomy-only baselines: an embedding-based matching approach and a direct LLM-based prediction approach. (b) Comparison of gradual performance improvements over these baselines, motivating our data-driven profile and disambiguation rule generation.}
    \label{fig:observations}
\end{figure*}

\subsection{LLM-based HTC}
To avoid both model training and the dependence on labeled data, another line of work performs HTC in a zero-shot manner. Early methods score label hypotheses with pretrained Natural Language Inference (NLI) models \citep{yin2019benchmarking} or match documents to labels with Sentence-BERT and Upwards Score Propagation (USP) \citep{bongiovanni2023zero}. More recent methods bring in LLMs, often as an aid to such models: LLMs add virtual child nodes for embedding matching \citep{paletto2024label} or choose among candidates pre-filtered by an NLI or embedding model \citep{bhambhoria2023simple, tabatabaei2025can}. HiEPS \citep{xia2025ensembling} draws on the LLM's own ability under diverse prompting strategies, ensembling their predictions with path-valid voting. However, all of these methods rely solely on taxonomy semantics, which may be insufficient to capture the fine-grained distinctions observed in labeled data.

HCPD combines the two lines of work: like few-shot HTC, it uses a few labeled documents per class, and like zero-shot LLM-based methods, it uses the LLM itself as the classifier and updates no parameters. It uses the LLM also to distill these documents into explicit classification criteria, without relying on a separately trained or embedding model. Whereas HiEPS varies how the LLM is prompted, HCPD changes what the LLM is told about each class.

\section{Motivating Observations}
\label{sec:observation}

We present two motivating observations on confusion-prone subtaxonomies drawn from standard benchmarks: Amazon (\textit{grocery gourmet food}), DBpedia (\textit{agent}),
and WOS (\textit{medical science}, \textit{biochemistry}).
See Appendix~\ref{sec:appendix_observation_details} for more experimental details.

\paragraph{O1. Taxonomy semantics alone are not enough.}
Without empirical grounding, methods relying solely on taxonomy semantics fail to resolve local ambiguity and yield systematic errors, even when given full root-to-leaf paths (orange bars, Figure~\ref{fig:observation_plots}). For example, out of $16$ documents on \textit{sprains and strains}, \textit{sports injuries} is the top predicted candidate for both baselines, receiving $11$ assignments from the LLM and $8$ from the embedding approach: the two class names are equally plausible for an injury document, and taxonomy semantics provide no explicit criteria to distinguish between such overlapping cases.

We therefore ground classes in data-driven profiles, extracting class-specific details such as central subject, typical scope and keywords from a sample of each class's documents. Reading what these classes actually contain separates them: for the embedding approach, accuracy on \textit{sprains and strains} rises from $6/16$ to $10/16$, and the documents it misassigns to \textit{sports injuries} drop from $8$ to $3$. The same holds globally: data-driven profiles (blue bars) improve every dataset under both regimes, by $+3.6$, $+2.4$ and $+5.7$ for the LLM and $+6.5$, $+6.6$ and $+0.3$ for embedding matching.
Two simpler alternatives fail to yield comparable gains. Profiles generated from taxonomy semantics alone (green bars) merely restate what the path implies, degrading LLM performance on DBpedia (88.5\% $\to$ 88.1\%) and falling below plain embedding matching on Amazon (34.8\% $\to$ 33.0\%) and WOS (51.7\% $\to$ 50.0\%). Similarly, providing raw documents as few-shot in-context examples (gray bars) consistently trails data-driven profiles across all three datasets.

\paragraph{O2. Some labels are systematically confusable.}
Profiles describe each class in isolation, sharpening what a class is about without stating what separates it from its nearest neighbor, so neighboring classes remain systematically confusable. In WOS, data-driven profiles raise \textit{northern blotting} from $8/77$ to $39/77$ for the LLM, yet $26$ of the remaining errors still go to \textit{molecular biology}, the same direction of confusion seen without profiles. Profile-augmented matching narrows the candidate pool but leaves final decision boundaries implicit, so top-ranking labels remain ambiguous.

To resolve this, we extract explicit, LLM-based pairwise disambiguation rules by measuring directional confusions on reference documents. Re-ranking the initial predictions with these rules navigates local ambiguity, raising \textit{northern blotting} to $56/77$.
Globally, this explicit disambiguation yields further gains of $+3.4$ on Amazon, $+1.1$ on DBpedia and $+0.9$ on WOS over profile-only matching (purple bars).

\begin{figure*}[htb!]
    \centering
    \includegraphics[width=\textwidth]{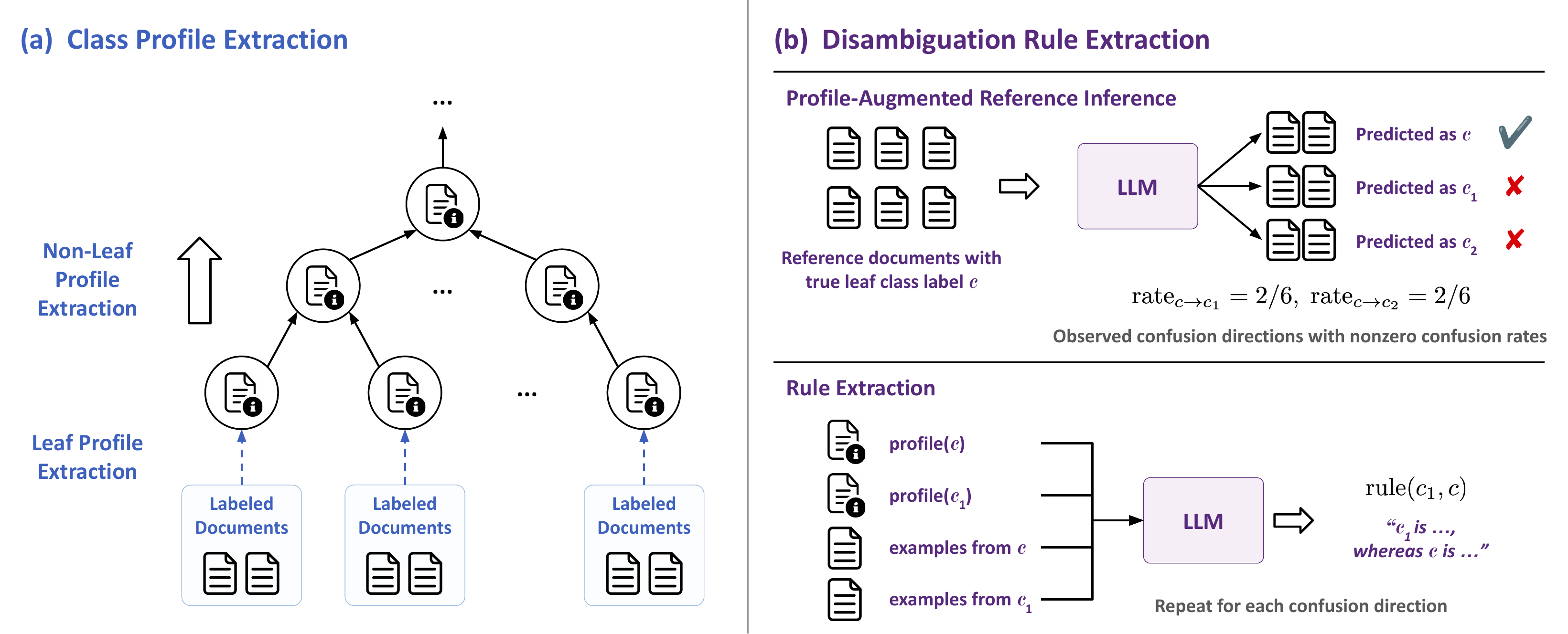}
    \caption{Overview of the HCPD Classification Rule Extraction phase. (a) Class Profile Extraction builds profiles bottom-up, starting from the leaf classes $c_{L} \in \mathcal{T}_{L}$. (b) Disambiguation Rule Extraction derives pairwise contrastive rules from the confusions observed between ground-truth and predicted labels.}
    \label{fig:method_classification_rule_extraction}
\end{figure*}

\section{Method}
\label{sec:method}
We introduce \textbf{H}ierarchical Text Classification via \textbf{C}lass \textbf{P}rofiling and \textbf{D}isambiguation (\textbf{HCPD}).
HCPD first derives taxonomy-wide class profiles and pairwise disambiguation rules from a small set of reference documents (Section~\ref{subsec:rule_extraction}).
It then performs top-down hierarchical inference with a final confusion-aware refinement step (Section~\ref{subsec:inference}).

\subsection{Task Definition}
\label{subsec:task_definition}
We consider hierarchical text classification over a predefined taxonomy $\mathcal{T}$, where $\mathcal{T}_{\ell}$ denotes the set of class labels at hierarchy level $\ell$. 
Given an input document $x$, the goal is to predict a valid hierarchical label sequence
\[
\mathbf{y} = (y_1, y_2, \dots, y_L),
\]
where $y_\ell \in \mathcal{T}_{\ell}$ denotes the class label of $x$ at hierarchy level $\ell$, and every $(y_{\ell}, y_{\ell+1})$ pair satisfies the hierarchical parent-child constraint in $\mathcal{T}$. 
In our setup, each document is associated with a unique annotated hierarchical label path for evaluation.

\subsection{Classification Rule Extraction}
\label{subsec:rule_extraction}
This step relies on a small set of labeled documents, which we call the \emph{reference set} $\mathcal{D}$: for each leaf class $c_L \in \mathcal{T}_L$ we sample up to $m$ training documents $\{x^{c_L}_{i}\}_{i=1}^{m}$. The reference set is disjoint from the evaluation data and is the only labeled supervision HCPD uses; Appendix~\ref{sec:appendix_eda} reports how many documents this amounts to at each budget $m$.

\paragraph{Class Profile Extraction.}
For each leaf class $c_{L} \in \mathcal{T}_{L}$, we prompt the LLM (Figure~\ref{subfig:appendix_profile_leaf_prompt}) with its reference documents $\{x^{c_{L}}_{i}\}_{i=1}^{m}$ to synthesize a descriptive class profile, $\mathrm{profile}(c_{L})$ (Figure~\ref{fig:method_classification_rule_extraction}(a)).
The profile summarizes the central subject of the class, its typical scope in the vocabulary of the given documents, and what separates the class from the classes it is most easily mistaken for.

We then recursively synthesize non-leaf profiles from those of their child classes. Starting from level $L-1$ and proceeding upward, for each non-leaf class $c_{\ell} \in \mathcal{T}_{\ell}$, we prompt the LLM (Figure~\ref{subfig:appendix_profile_nonleaf_prompt}) to name the general kind of class its children form and the sub-groups it contains, producing $\mathrm{profile}(c_{\ell})$.
This recursive procedure yields a profile for every node in the hierarchy, providing a data-grounded representation of the taxonomy.

\begin{figure*}[htb!]
    \centering
    \includegraphics[width=\textwidth]{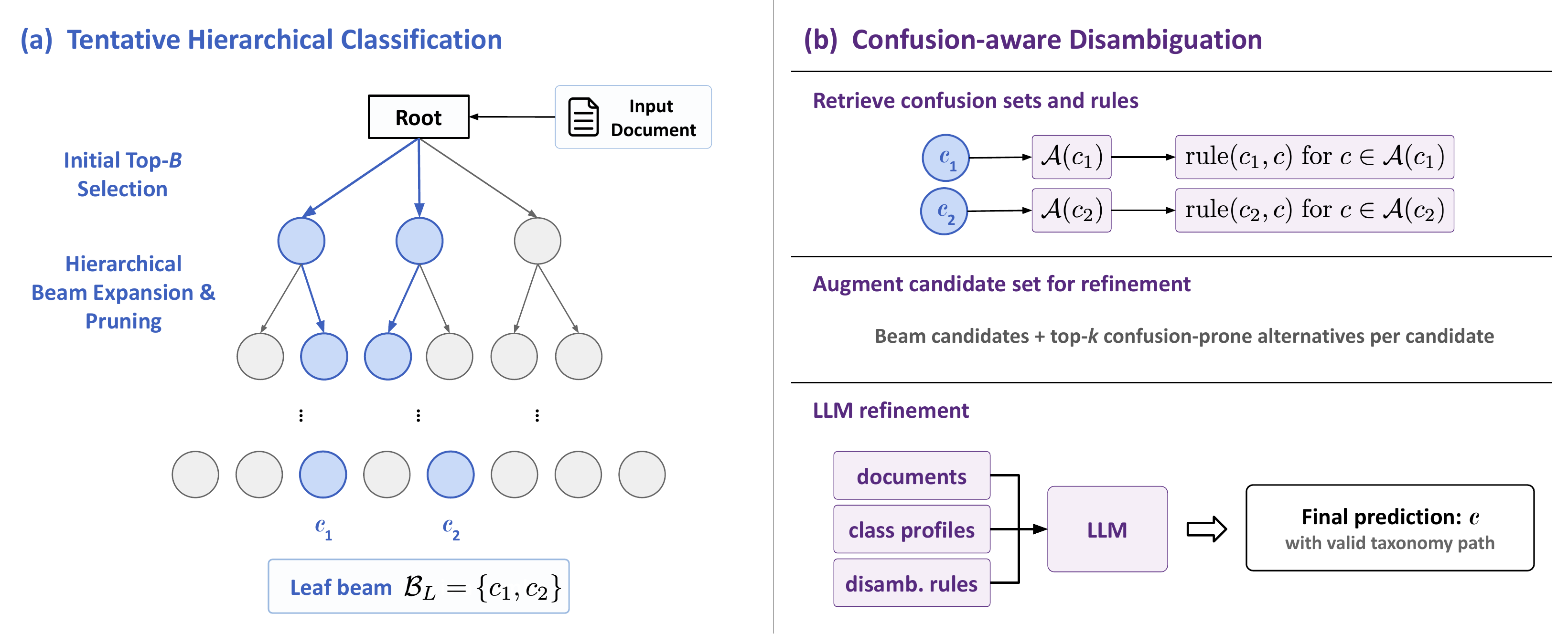}
    \caption{Overview of HCPD inference. (a) Tentative Hierarchical Classification routes the document top-down with LLM-guided beam search to a set of leaf candidates. (b) Confusion-aware Disambiguation adds the top-ranked confusion-prone alternatives retrieved offline, and a final call refines the prediction using their rules.}
    \label{fig:method_inference}
\end{figure*}

\paragraph{Disambiguation Rule Extraction.}
Even with class profiles, some categories remain systematically confusable (Figure~\ref{fig:method_classification_rule_extraction}(b)). We therefore extract pairwise disambiguation criteria from the confusions observed on the reference set.

Concretely, after building the class profiles, we classify every document in $\mathcal{D}$ using the class profiles alone and compare the predictions with the ground truth.
For each ordered pair of leaf classes $(c, c') \in \mathcal{T}_L \times \mathcal{T}_L$, we compute the directional confusion rate
\begin{equation}
\mathrm{rate}_{c \rightarrow c'}
=
\frac{\#\{x : y(x)=c, \hat{y}(x)=c'\}}{\#\{x : y(x)=c\}},
\end{equation}
where $y(x)$ and $\hat{y}(x)$ denote the ground-truth and predicted leaf labels, respectively.

This directional formulation is important because confusion is often asymmetric: a class whose scope is broad, or whose name reads as the generic version of its neighbours, absorbs documents from the narrower classes around it, while few of its own documents are lost the other way (Section~\ref{subsec:directional}).
A symmetric measure would conflate this dynamic into a single scalar value, whereas directional scoring allows us to target the correction explicitly toward the class absorbing the misclassifications.

For each class $c'$, let $\mathcal{A}(c')$ be the set of classes whose reference documents were mispredicted as $c'$, i.e., $\mathcal{A}(c')=\{c \in \mathcal{T}_L : c \neq c',\ \mathrm{rate}_{c\rightarrow c'}>0\}$.
In words, $\mathcal{A}(c')$ holds the classes that were actually confused with $c'$ on the reference set, not those that merely look confusable.
For every such pair, we prompt the LLM (Figure~\ref{fig:appendix_rule_extraction_prompt}) with the profiles and reference documents of both classes to generate a contrastive rule $\mathrm{rule}(c',c)$, a short piece of text that states how to tell $c'$ apart from $c$.
Each class $c'$ thus carries one rule per class in $\mathcal{A}(c')$, which the inference stage retrieves.

\subsection{Top-down Inference with Disambiguation}
\label{subsec:inference}
A straightforward way to use class profiles is to place every class together with its profile in a single prompt and let the LLM choose one.
Such a flat formulation scales linearly with the taxonomy and quickly becomes impractical as the label space grows. HCPD therefore decomposes the decision along the hierarchy, so that each call weighs only the children of the classes currently under consideration, with the context restricted to their profiles.

\paragraph{Tentative Hierarchical Prediction.}
Given an input document $x$, HCPD performs top-down hierarchical prediction with LLM-guided beam search (Figure~\ref{fig:method_inference}(a)).
At level $\ell$, let $\mathcal{C}_{\ell}$ denote the candidate set, where $\mathcal{C}_{1}=\mathcal{T}_{1}$ and, for $\ell>1$, $\mathcal{C}_{\ell}$ is given by the union of the children of the classes retained at level $\ell-1$.
Using the class profiles $\{\mathrm{profile}(c)\}_{c \in \mathcal{C}_{\ell}}$, we prompt the LLM (Figure~\ref{subfig:appendix_inference_td_prompt}) to select the top-$B$ most plausible classes from $\mathcal{C}_{\ell}$.
This produces an ordered beam
\[
\mathcal{B}_{\ell} = (b_{\ell,1}, \dots, b_{\ell,B}).
\]
Repeating this process from $\ell=1$ to $\ell=L$ yields a small set of leaf candidates $\mathcal{B}_{L}$ together with their taxonomy-consistent paths, and a final call (Figure~\ref{subfig:appendix_inference_path_prompt}) selects one of them as the tentative prediction.

\paragraph{Confusion-aware Disambiguation.}
Because tentative predictions rely on individual class profiles that describe labels independently, they often struggle with borderline cases where class boundaries overlap. We therefore refine the initial prediction using the disambiguation rules extracted in Section~\ref{subsec:rule_extraction} (Figure~\ref{fig:method_inference}(b)).

For each candidate $c' \in \mathcal{B}_{L}$ we retrieve its confusion set $\mathcal{A}(c')$, keep the $K$ classes with the highest $\mathrm{rate}_{c \rightarrow c'}$ together with the corresponding rules, and add them to $\mathcal{B}_{L}$ to form a refined candidate set.
We then prompt the LLM (Figure~\ref{subfig:appendix_inference_path_prompt}) with the taxonomy paths of these candidates, the profiles of the classes along those paths, the retrieved rules, and the tentative prediction as the answer to revise.
The class returned by this call is the final prediction.

\begin{table*}[!ht]
\caption{Comparisons of Micro-F1 (\%), Macro-F1 (\%), and Example-F1 (\%) using \textbf{GPT-5.4-mini} LLM backbone.}
\label{table:eval_main_gpt}
\centering
\setlength{\tabcolsep}{5pt}
\resizebox{1.0\textwidth}{!}{
\begin{tabular}{lccc|ccc|ccc|ccc}
\toprule
\multirow{2}{*}{Method} & \multicolumn{3}{c|}{} & \multicolumn{3}{c|}{\textbf{WOS}} & \multicolumn{3}{c|}{\textbf{DBpedia}} & \multicolumn{3}{c}{\textbf{Amazon}} \\
\cline{5-13}
 &  &  &  & Micro-F1 & Macro-F1 & Example-F1 & Micro-F1 & Macro-F1 & Example-F1 & Micro-F1 & Macro-F1 & Example-F1 \\
\midrule
BART-NLI &  &  &  & 50.90\sd{0.00} & 43.85\sd{0.00} & 50.90\sd{0.00} & 69.42\sd{0.00} & 60.66\sd{0.00} & 69.42\sd{0.00} & 23.95\sd{0.00} & 8.07\sd{0.00} & 23.95\sd{0.00} \\
BART-NLI+LLM &  &  &  & 54.85\sd{0.38} & 43.32\sd{0.56} & 54.85\sd{0.38} & 76.53\sd{0.37} & 69.35\sd{0.13} & 76.53\sd{0.37} & 33.68\sd{0.48} & 14.05\sd{0.51} & 33.68\sd{0.48} \\
USP &  &  &  & 62.79\sd{0.00} & 49.15\sd{0.00} & 62.79\sd{0.00} & 78.67\sd{0.00} & 63.81\sd{0.00} & 78.67\sd{0.00} & 39.81\sd{0.00} & 18.69\sd{0.00} & 39.46\sd{0.00} \\
HiLA+UP &  &  &  & 56.14\sd{0.30} & 41.98\sd{0.60} & 56.14\sd{0.30} & 79.77\sd{0.38} & 67.10\sd{0.47} & 79.77\sd{0.38} & 48.65\sd{0.56} & 26.25\sd{0.23} & 48.17\sd{0.61} \\
HiEPS &  &  &  & 65.41\sd{0.08} & 54.43\sd{0.23} & 65.41\sd{0.08} & 92.51\sd{0.13} & 85.34\sd{0.06} & 92.51\sd{0.13} & 69.95\sd{0.09} & 32.17\sd{0.14} & 69.93\sd{0.09} \\
\midrule
\textbf{HCPD} & \textbf{TD} & \textbf{Prof.} & \textbf{Dis.} &  &  &  &  &  &  &  &  &  \\
\midrule
 & - & - & - & 62.79\sd{0.28} & 51.70\sd{0.22} & 62.69\sd{0.27} & 92.03\sd{0.07} & 84.29\sd{0.34} & 91.99\sd{0.07} & 67.60\sd{0.31} & 31.69\sd{0.23} & 67.56\sd{0.31} \\
 & - & \checkmark & - & 68.07\sd{0.24} & 58.52\sd{0.26} & 68.05\sd{0.23} & 94.95\sd{0.28} & 90.29\sd{0.75} & 94.87\sd{0.30} & 68.43\sd{0.38} & 34.59\sd{0.45} & 68.39\sd{0.37} \\
 & - & \checkmark & \checkmark & 69.21\sd{0.28} & 59.76\sd{0.69} & 69.19\sd{0.27} & 95.25\sd{0.33} & \underline{90.86}\sd{0.68} & 95.17\sd{0.35} & 69.25\sd{0.30} & 35.85\sd{0.18} & 69.21\sd{0.29} \\
 & \checkmark & - & - & 65.96\sd{0.41} & 56.26\sd{0.23} & 65.96\sd{0.41} & 90.77\sd{0.23} & 82.47\sd{0.07} & 90.77\sd{0.23} & 67.51\sd{0.15} & 31.92\sd{0.43} & 67.51\sd{0.15} \\
 & \checkmark & \checkmark & - & \underline{70.78}\sd{0.98} & \underline{61.84}\sd{1.26} & \underline{70.78}\sd{0.98} & \underline{95.38}\sd{0.10} & 90.83\sd{0.60} & \underline{95.38}\sd{0.10} & \underline{70.91}\sd{0.36} & \underline{37.17}\sd{0.56} & \underline{70.91}\sd{0.36} \\
 & \checkmark & \checkmark & \checkmark & \textbf{71.64}\sd{0.91} & \textbf{62.67}\sd{1.23} & \textbf{71.64}\sd{0.91} & \textbf{95.86}\sd{0.15} & \textbf{91.17}\sd{0.62} & \textbf{95.86}\sd{0.15} & \textbf{71.43}\sd{0.44} & \textbf{37.98}\sd{0.82} & \textbf{71.43}\sd{0.44} \\
\bottomrule
\end{tabular}
}
\end{table*}

\begin{table*}[t]
\caption{Comparisons of Micro-F1 (\%), Macro-F1 (\%), and Example-F1 (\%) using \textbf{Qwen-2.5-32B-Instruct} LLM backbone.}
\label{table:eval_main_qwen}
\centering
\setlength{\tabcolsep}{5pt} 
\resizebox{1.0\textwidth}{!}{

\begin{tabular}{lccc|ccc|ccc|ccc}
\toprule
\multirow{2}{*}{Method} & \multicolumn{3}{c|}{} & \multicolumn{3}{c|}{\textbf{WOS}} & \multicolumn{3}{c|}{\textbf{DBpedia}} & \multicolumn{3}{c}{\textbf{Amazon}} \\
\cline{5-13}
 &  &  &  & Micro-F1 & Macro-F1 & Example-F1 & Micro-F1 & Macro-F1 & Example-F1 & Micro-F1 & Macro-F1 & Example-F1 \\
\midrule
BART-NLI &  &  &  & 50.90\sd{0.00} & 43.85\sd{0.00} & 50.90\sd{0.00} & 69.42\sd{0.00} & 60.66\sd{0.00} & 69.42\sd{0.00} & 23.95\sd{0.00} & 8.07\sd{0.00} & 23.95\sd{0.00} \\
BART-NLI+LLM &  &  &  & 47.92\sd{0.15} & 36.99\sd{0.56} & 47.92\sd{0.15} & 74.84\sd{0.25} & 68.06\sd{0.49} & 74.84\sd{0.25} & 32.29\sd{0.14} & 13.37\sd{0.51} & 32.29\sd{0.14} \\
USP &  &  &  & 62.79\sd{0.00} & 49.15\sd{0.00} & 62.79\sd{0.00} & 78.67\sd{0.00} & 63.81\sd{0.00} & 78.67\sd{0.00} & 39.81\sd{0.00} & 18.69\sd{0.00} & 39.46\sd{0.00} \\
HiLA+UP &  &  &  & 55.35\sd{0.23} & 40.92\sd{0.53} & 55.35\sd{0.23} & 79.36\sd{0.11} & 66.02\sd{0.04} & 79.36\sd{0.11} & 43.00\sd{0.46} & 20.95\sd{0.13} & 42.52\sd{0.46} \\
HiEPS &  &  &  & 66.99\sd{0.24} & 56.96\sd{0.25} & 66.99\sd{0.24} & 93.63\sd{0.19} & 86.80\sd{0.02} & 93.63\sd{0.19} & 65.60\sd{0.07} & 29.33\sd{0.19} & 65.34\sd{0.05} \\
\midrule
\textbf{HCPD} & \textbf{TD} & \textbf{Prof.} & \textbf{Dis.} &  &  &  &  &  &  &  &  &  \\
\midrule
 & - & - & - & 65.49\sd{0.02} & 55.20\sd{0.10} & 65.27\sd{0.03} & 91.39\sd{0.01} & 82.65\sd{0.04} & 91.36\sd{0.01} & 55.89\sd{0.16} & 24.17\sd{0.09} & 55.84\sd{0.15} \\
 & - & \checkmark & - & 66.45\sd{0.80} & 56.49\sd{0.85} & 66.15\sd{0.80} & 91.59\sd{0.39} & 84.13\sd{1.04} & 91.53\sd{0.40} & 58.32\sd{0.98} & 25.33\sd{0.47} & 58.18\sd{0.97} \\
 & - & \checkmark & \checkmark & 67.88\sd{0.75} & 58.64\sd{0.63} & 67.57\sd{0.74} & \underline{93.96}\sd{0.45} & \underline{88.90}\sd{0.28} & \underline{93.89}\sd{0.47} & 61.30\sd{0.93} & 29.72\sd{0.63} & 61.15\sd{0.90} \\
 & \checkmark & - & - & 66.01\sd{0.22} & 55.61\sd{0.24} & 66.01\sd{0.22} & 87.31\sd{0.02} & 78.10\sd{0.20} & 87.31\sd{0.02} & 62.81\sd{0.12} & 27.56\sd{0.11} & 62.81\sd{0.12} \\
 & \checkmark & \checkmark & - & \underline{69.54}\sd{0.16} & \underline{59.09}\sd{0.37} & \underline{69.54}\sd{0.16} & 93.66\sd{0.41} & 88.40\sd{1.01} & 93.66\sd{0.41} & \underline{67.26}\sd{0.11} & \underline{31.49}\sd{0.54} & \underline{67.26}\sd{0.11} \\
 & \checkmark & \checkmark & \checkmark & \textbf{70.47}\sd{0.34} & \textbf{60.36}\sd{0.31} & \textbf{70.47}\sd{0.34} & \textbf{94.73}\sd{0.09} & \textbf{90.34}\sd{0.45} & \textbf{94.73}\sd{0.09} & \textbf{67.33}\sd{0.14} & \textbf{32.46}\sd{0.65} & \textbf{67.33}\sd{0.14} \\
\bottomrule
\end{tabular}
}

\end{table*}

\section{Evaluation}
\label{sec:evaluation}
\subsection{Experimental Setup}
\paragraph{Datasets.}
We evaluate our framework on three public hierarchical text classification datasets: 
\textbf{WOS}~\citep{kowsari2017hdltex} with a two-level hierarchy of 7 and 134 classes, \textbf{DBpedia}~\citep{lehmann2015dbpedia} with a three-level hierarchy of 9, 70, and 219 classes, and \textbf{Amazon}~\citep{mcauley2013hidden} with a three-level hierarchy of 6, 64, and 472 classes. 
Following~\citet{xia2025ensembling}, we use the same evaluation split, consisting of 4,698 examples for WOS and 5,000 examples each for DBpedia and Amazon. 
A more detailed dataset analysis is provided in Appendix~\ref{sec:appendix_eda}.

\paragraph{Metrics.}
Following prior work~\citep{xia2025ensembling}, we report Micro-F1, Macro-F1, and Example-F1.
Micro-F1 pools labels across all documents and thus reflects overall performance, whereas Macro-F1 averages F1 over classes and thus reflects per-class performance.
Example-F1 instead averages F1 over documents; it coincides with Micro-F1 unless some predicted paths have missing or invalid levels.
More details are provided in Appendix~\ref{app:metrics}.

\begin{table*}[!t]
\caption{Class profiles versus few-shot examples with \textbf{GPT-5.4-mini}. At the same $m$, both use the same documents. All rows follow the \textbf{Prof.} or \textbf{TD}+\textbf{Prof.} setting, and Few-shot inserts the documents as in-context examples in place of the profiles. \textit{Input tokens} is the average per classified document, over all calls. A dash marks a prompt that exceeds the 272k input limit of the backbone.}
\label{table:eval_fewshot}
\centering
\setlength{\tabcolsep}{5pt}
\resizebox{0.98\textwidth}{!}{
\begin{tabular}{ll|ccc|ccc|ccc}
\toprule
\multicolumn{2}{c|}{\multirow{2}{*}{Method}} & \multicolumn{3}{c|}{\textbf{WOS}} & \multicolumn{3}{c|}{\textbf{DBpedia}} & \multicolumn{3}{c}{\textbf{Amazon}} \\
\cline{3-11}
\multicolumn{2}{c|}{} & Micro-F1 & Macro-F1 & Input tokens & Micro-F1 & Macro-F1 & Input tokens & Micro-F1 & Macro-F1 & Input tokens \\
\midrule
\multirow{5}{*}{\textbf{w/o TD}} & Few-shot ($m{=}3$) & 63.92 & 53.18 & 120.9k & 93.88 & 88.05 & 140.3k & 67.67 & 33.23 & 179.2k \\
& Few-shot ($m{=}10$) & -- & -- & -- & -- & -- & -- & -- & -- & -- \\
& Profile ($m{=}3$) & 66.94 & 57.43 & 16.8k & 94.51 & 89.13 & 29.0k & 67.13 & 32.82 & 66.6k \\
& Profile ($m{=}10$) & \textbf{68.15} & \textbf{58.76} & 17.8k & \textbf{95.07} & \textbf{90.73} & 30.6k & \underline{68.67} & \underline{34.13} & 68.9k \\
& Profile ($m{=}20$) & \underline{67.68} & \underline{57.46} & 18.2k & \underline{94.79} & \underline{89.75} & 30.6k & \textbf{68.69} & \textbf{35.33} & 71.2k \\
\midrule
\multirow{5}{*}{\textbf{TD}} & Few-shot ($m{=}3$) & 68.95 & 59.79 & 86.8k & 93.50 & 87.46 & 41.8k & 69.61 & 35.83 & 33.3k \\
& Few-shot ($m{=}10$) & -- & -- & -- & 94.83 & 89.68 & 143.0k & 70.05 & 36.13 & 101.9k \\
& Profile ($m{=}3$) & 69.27 & 59.10 & 12.8k & 94.65 & 89.55 & 6.8k & 68.25 & 34.32 & 8.6k \\
& Profile ($m{=}10$) & \underline{70.10} & \underline{61.23} & 14.0k & \textbf{95.28} & \textbf{90.81} & 7.1k & \underline{70.96} & \underline{37.27} & 8.1k \\
& Profile ($m{=}20$) & \textbf{70.31} & \textbf{61.37} & 14.1k & \underline{95.19} & \underline{90.69} & 6.9k & \textbf{71.89} & \textbf{37.93} & 8.5k \\
\bottomrule
\end{tabular}
}
\end{table*}

\paragraph{Baselines.}
We compare HCPD against the following HTC methods that require no parameter updates.
For a fair comparison, all LLM-based baselines use the same LLM backbone as HCPD.
\begin{list}{\textbullet}{\setlength{\leftmargin}{0.9em}\setlength{\itemindent}{0pt}\setlength{\labelsep}{0.35em}\setlength{\itemsep}{0.15em}\setlength{\parsep}{0pt}\setlength{\parskip}{0pt}\setlength{\topsep}{0.2em}}
    \item \textbf{BART-NLI} \citep{yin2019benchmarking}  performs zero-shot HTC via textual entailment.
    \item \textbf{BART-NLI+LLM} \citep{bhambhoria2023simple}  retrieves candidate labels with an entailment model and selects among them with an LLM.
    \item \textbf{USP} \citep{bongiovanni2023zero} scores document-label embedding similarity and propagates leaf scores upward.
    \item \textbf{HiLA+UP} \citep{paletto2024label} deepens the label hierarchy with an LLM, then applies USP.
    \item \textbf{HiEPS} \citep{xia2025ensembling} ensembles diverse prompting strategies with path-valid voting.
\end{list}

These methods are zero-shot, whereas HCPD uses a few labeled documents per class.
We therefore also compare against few-shot prompting baselines that use the same labeled documents as in-context examples in Section~\ref{subsec:fewshot}.

\paragraph{Implementation Details.}
We use two LLM backbones, the closed-source GPT-5.4-mini~\citep{singh2025openai} and the open-source Qwen2.5-32B-Instruct~\citep{qwen2025qwen25technicalreport}, with up to $m=10$ documents per class (Table~\ref{tab:data:used} reports the resulting totals), a beam size of $B=5$, and the top $K=5$ confusion-prone alternatives for disambiguation.
Since document sampling and LLM decoding are stochastic, Tables~\ref{table:eval_main_gpt} and~\ref{table:eval_main_qwen} report the mean and standard deviation over three random seeds, and all other tables a single run.
Robustness to $m$ is analyzed in Section~\ref{subsec:fewshot}, and to $B$ and each seed's sample in Section~\ref{subsec:analysis}; further implementation details are in Appendix~\ref{sec:implementation}.

\subsection{Main Results}
\label{subsec:main_results}
\paragraph{Comparison with Baselines.}
Tables~\ref{table:eval_main_gpt} and~\ref{table:eval_main_qwen} compare HCPD against representative zero-shot HTC baselines.
With both the closed-source (GPT-5.4-mini) and the open-source (Qwen2.5-32B-Instruct) backbone, HCPD consistently achieves the highest performance across all datasets and metrics.
Against the strongest baseline, HiEPS, it gains 6.23 Micro-F1 and 8.24 Macro-F1 on WOS under GPT-5.4-mini, and the margin is generally larger in Macro-F1 than in Micro-F1.
The gap is clearest on Amazon, where the gain is 1.48 Micro-F1 against 5.81 Macro-F1 under GPT-5.4-mini and 1.73 against 3.13 under Qwen2.5-32B-Instruct, indicating that the improvement comes from rare classes rather than from the frequent head.

\paragraph{Ablation Study.}
The lower block of Tables~\ref{table:eval_main_gpt} and~\ref{table:eval_main_qwen} presents an ablation study evaluating three core design choices: top-down hierarchical inference (\textbf{TD}), data-driven class profiles (\textbf{Prof.}), and confusion-aware pairwise disambiguation (\textbf{Dis.}), the last of which refines a prediction made with class profiles and is therefore conditioned on \textbf{Prof.}


The ablation reveals three findings.
First, \textbf{TD} alone is not sufficient: with class names only, it can even fall behind \textbf{w/o TD} (flat setting, Figure~\ref{subfig:appendix_inference_path_prompt}), dropping from 92.03 to 90.77 Micro-F1 on DBpedia with GPT-5.4-mini and from 91.39 to 87.31 with Qwen2.5-32B-Instruct, as decomposing by level removes the global view while a bare class name cannot make the local decision reliable.
Second, profiles supply what class names lack, improving all three metrics on every dataset and backbone, and they help more under \textbf{TD} in 5 of the 6 cases, since \textbf{w/o TD} a single prompt must carry every profile at once whereas \textbf{TD} presents only the children under consideration.
Third, \textbf{Dis.} adds a further gain in all 12 cases, by +1.08 Micro-F1 and +1.71 Macro-F1 on average, since profiles describe each class on its own whereas the rules state what separates two classes that are actually confused; Appendix~\ref{subsec:appendix_reselection} separates the effect of the added candidates from that of the rules.

\begin{table*}[!t]
\caption{Per-seed scores on WOS, where each seed selects a different set of sampled documents. \textcolor{red}{$\uparrow$} in a cell gives the gain over the column to its left. Both \textbf{Prof.} and \textbf{Dis.} improve the score on every seed.}
\label{table:eval_seeds}
\centering
\setlength{\tabcolsep}{4pt}
\renewcommand{\arraystretch}{1.2}
\resizebox{\textwidth}{!}{
\begin{tabular}{c|cc|cc|cc|cc|cc|cc}
\toprule
 & \multicolumn{6}{c|}{\textit{GPT-5.4-mini}} & \multicolumn{6}{c}{\textit{Qwen2.5-32B-Instruct}} \\
\cmidrule(lr){2-7} \cmidrule(lr){8-13}
 & \multicolumn{2}{c|}{\textbf{TD}} & \multicolumn{2}{c|}{\textbf{TD} + \textbf{Prof.}} & \multicolumn{2}{c|}{\textbf{TD} + \textbf{Prof.} + \textbf{Dis.}} & \multicolumn{2}{c|}{\textbf{TD}} & \multicolumn{2}{c|}{\textbf{TD} + \textbf{Prof.}} & \multicolumn{2}{c}{\textbf{TD} + \textbf{Prof.} + \textbf{Dis.}} \\
\cmidrule(lr){2-3} \cmidrule(lr){4-5} \cmidrule(lr){6-7} \cmidrule(lr){8-9} \cmidrule(lr){10-11} \cmidrule(lr){12-13}
 & Micro-F1 & Macro-F1 & Micro-F1 & Macro-F1 & Micro-F1 & Macro-F1 & Micro-F1 & Macro-F1 & Micro-F1 & Macro-F1 & Micro-F1 & Macro-F1 \\
\midrule
$s_1$ & 65.50 & 56.07 & 70.10\dt{4.60} & 61.23\dt{5.16} & \textbf{71.07}\dt{0.97} & \textbf{62.01}\dt{0.78} & 65.82 & 55.42 & 69.38\dt{3.56} & 58.77\dt{3.35} & \textbf{70.30}\dt{0.92} & \textbf{60.15}\dt{1.38} \\
$s_2$ & 66.10 & 56.19 & 71.90\dt{5.80} & 63.29\dt{7.10} & \textbf{72.69}\dt{0.79} & \textbf{64.09}\dt{0.80} & 65.95 & 55.53 & 69.69\dt{3.74} & 59.49\dt{3.96} & \textbf{70.86}\dt{1.17} & \textbf{60.71}\dt{1.22} \\
$s_3$ & 66.28 & 56.51 & 70.35\dt{4.07} & 61.01\dt{4.50} & \textbf{71.17}\dt{0.82} & \textbf{61.92}\dt{0.91} & 66.25 & 55.88 & 69.56\dt{3.31} & 59.00\dt{3.12} & \textbf{70.24}\dt{0.68} & \textbf{60.22}\dt{1.22} \\
\cmidrule{1-13}
M $\pm$ Std & 65.96 $\pm$ 0.41 & 56.26 $\pm$ 0.23 & 70.78 $\pm$ 0.98 & 61.84 $\pm$ 1.26 & \textbf{71.64 $\pm$ 0.91} & \textbf{62.67 $\pm$ 1.23} & 66.01 $\pm$ 0.22 & 55.61 $\pm$ 0.24 & 69.54 $\pm$ 0.16 & 59.09 $\pm$ 0.37 & \textbf{70.47 $\pm$ 0.34} & \textbf{60.36 $\pm$ 0.31} \\
\bottomrule
\end{tabular}
}
\end{table*}

\subsection{Class Profiles vs.\ Few-shot Prompting}
\label{subsec:fewshot}
We compare two ways of exploiting the same small set of labeled documents: distilling them into a class profile, or inserting them as in-context examples.
In Table~\ref{table:eval_fewshot}, class profiles outperform few-shot prompting at matched $m$ with far fewer tokens. The only exception is Amazon at $m{=}3$, where one-line reviews offer limited evidence for profiling, making raw exemplars slightly more effective.

Raising $m$ supplies what is missing, and is an option only for profiles: their length is bounded, leaving the input tokens essentially unchanged, whereas a few-shot prompt grows with $m$ and already exceeds the backbone's input limit \textbf{w/o TD} at $m{=}10$. Amazon accordingly keeps improving to $m{=}20$, while WOS and DBpedia peak at $m{=}10$.

\subsection{Directional Disambiguation}
\label{subsec:directional}
\begin{figure}[!t]
  \centering
  \includegraphics[width=0.95\columnwidth]{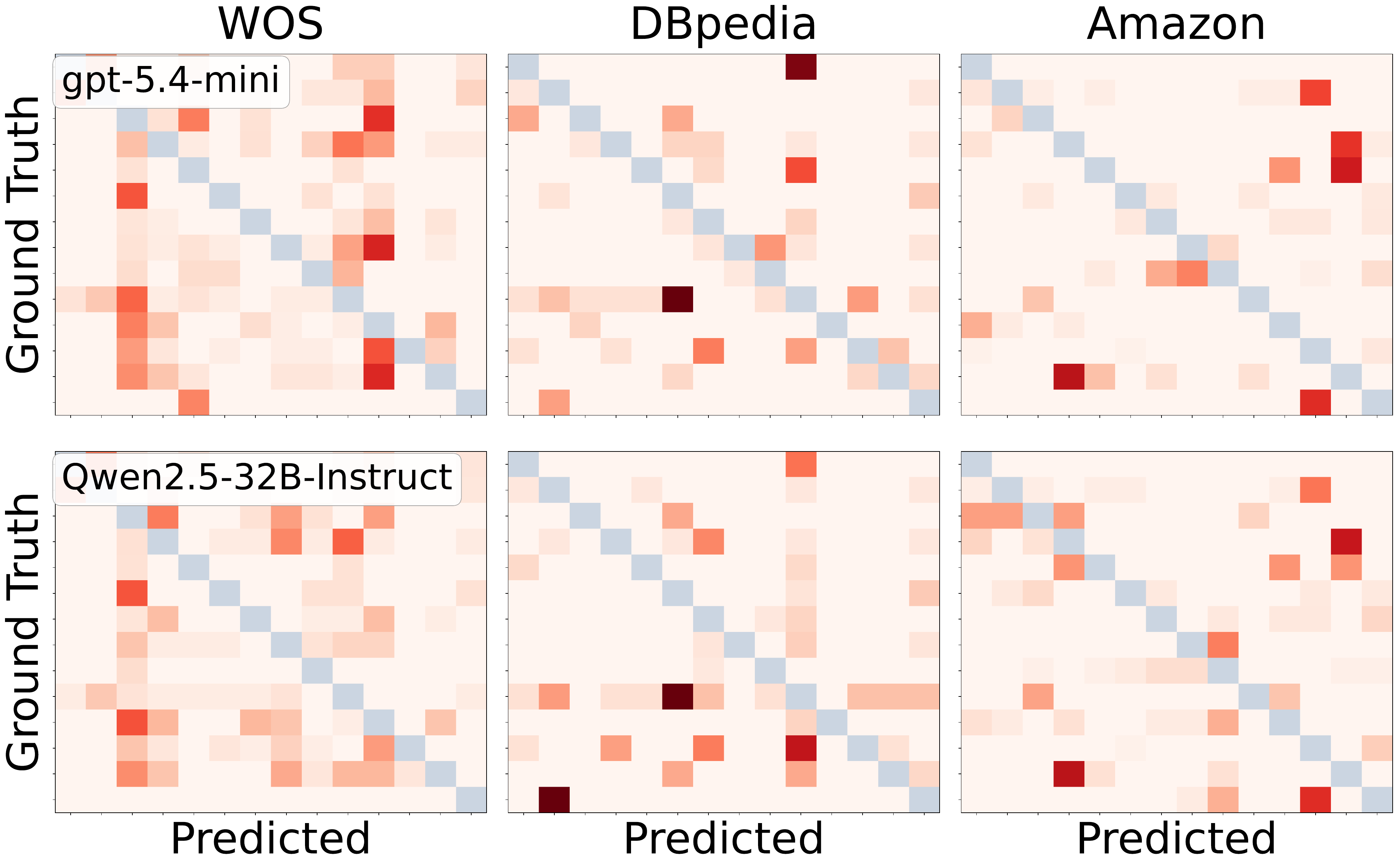}
  \caption{Directional confusion on the evaluation set under \textbf{TD} + \textbf{Prof.} Rows within a panel are ground-truth classes and columns predicted classes, and each cell is $\mathrm{rate}_{c \rightarrow c'}$ as in Eq.~(1). Top: GPT-5.4-mini; bottom: Qwen2.5-32B-Instruct.}
  \label{fig:eval_directional_confusion}
\end{figure}

Section~\ref{subsec:rule_extraction} attaches each rule to the class that absorbs the other, which presumes that $\mathrm{rate}_{c \rightarrow c'}$ and $\mathrm{rate}_{c' \rightarrow c}$ differ.
Figure~\ref{fig:eval_directional_confusion} confirms this on the evaluation set, restricted to the most confusable classes of two subtaxonomies per dataset.
Dark off-diagonal cells are rarely mirrored across the diagonal: on WOS, $\mathrm{rate}_{\text{genetics} \rightarrow \text{molecular biology}} = 0.21$ and $\mathrm{rate}_{\text{northern blotting} \rightarrow \text{molecular biology}} = 0.17$ while both reverse rates are at most $0.01$, and DBpedia and Amazon show the same pattern, e.g.\ $\mathrm{rate}_{\text{office holder} \rightarrow \text{member of parliament}} = 0.34$ against $0.00$.
Generic classes thus absorb their narrower neighbours without losing documents in return, so a symmetric measure would discard exactly the signal the rules are attached to.

\subsection{Robustness Analysis}
\label{subsec:analysis}
\paragraph{Robustness to Document Selection.}
Table~\ref{table:eval_seeds} evaluates the sensitivity of HCPD to the documents sampled for class profile construction and disambiguation rule extraction.
We repeat the pipeline with three seeds, each drawing a different sample, and report WOS, the dataset with the largest variation of the three.
Both \textbf{Prof.} and \textbf{Dis.} improve Micro-F1 on every seed and on both backbones, by 3.31 to 5.80 and by 0.68 to 1.17 respectively, and the same holds for Macro-F1.
The standard deviations of neighbouring columns overlap, but a seed moves all of them together, so the overlap does not mean the gains fall within noise; the other two datasets show the same pattern (Appendix~\ref{subsec:appendix_seeds}).

\paragraph{Beam Size.}
Table~\ref{table:eval_beam} studies the effect of the beam size $B$ under \textbf{TD}+\textbf{Prof.}
Narrowing the beam size to $B=3$ degrades performance across all datasets and backbones, as the correct parent node is often pruned before the lower levels can recover it.
Widening it to $B=7$ brings no consistent gain --- it helps only marginally on WOS and is worse elsewhere --- while consuming 1.1 to 1.4 times more input tokens per document. We therefore use $B=5$, where a moderate beam already captures the useful alternatives without enlarging the candidate set further.

\begin{table}[!t]
\caption{Sensitivity to the beam size $B$ (\textbf{TD}+\textbf{Prof.}).}
\label{table:eval_beam}
\centering
\setlength{\tabcolsep}{4pt}
\resizebox{0.9\columnwidth}{!}{
\begin{tabular}{c|cc|cc|cc}
\toprule
\multirow{2}{*}{$B$} & \multicolumn{2}{c|}{\textbf{WOS}} & \multicolumn{2}{c|}{\textbf{DBpedia}} & \multicolumn{2}{c}{\textbf{Amazon}} \\
\cline{2-7}
 & Micro-F1 & Macro-F1 & Micro-F1 & Macro-F1 & Micro-F1 & Macro-F1 \\
\midrule
\multicolumn{7}{l}{\textit{GPT-5.4-mini}} \\
\midrule
3 & 68.81 & 59.62 & 94.10 & 89.05 & 70.59 & 36.76 \\
5 & 70.10 & \textbf{61.23} & \textbf{95.28} & \textbf{90.81} & \textbf{70.96} & \textbf{37.27} \\
7 & \textbf{70.19} & 61.20 & 95.18 & 90.70 & 70.62 & 37.19 \\
\midrule
\multicolumn{7}{l}{\textit{Qwen2.5-32B-Instruct}} \\
\midrule
3 & 68.52 & 58.61 & 91.35 & 85.39 & 66.22 & 31.64 \\
5 & \textbf{69.38} & 58.77 & \textbf{93.46} & \textbf{88.30} & \textbf{67.32} & \textbf{32.08} \\
7 & 68.60 & \textbf{59.66} & 92.93 & 87.68 & 65.89 & 31.72 \\
\bottomrule
\end{tabular}
}
\end{table}

\section{Conclusion}
\label{sec:conclusion}
We introduced HCPD, a framework for hierarchical text classification that grounds LLM inference in labeled data rather than taxonomy semantics alone.
By distilling a handful of documents into class profiles and directional disambiguation rules, HCPD captures what each class contains and how it differs from its neighbors, outperforming zero-shot baselines and few-shot prompting.
Future work will explore constructing class profiles from external sources such as web text, removing the dependence on labeled documents.

\section*{Limitations}
We note three limitations of this work. First, the top-down beam search and sequential refinement introduce higher inference latency compared to flat baselines due to multi-step API round-trips, even though processing only relevant profiles per step keeps total token consumption lower than standard few-shot prompting (Appendix~\ref{sec:appendix_cost}). Second, our evaluation relies on benchmarks that annotate a single root-to-leaf path per document. However, the HCPD framework is inherently adaptable: because the beam maintains $B$ valid candidate paths, multi-label or partial-path predictions simply correspond to retaining top beam candidates or terminating the top-down descent early. Third, HCPD is currently limited to textual data, whereas real-world taxonomies often span multimodal inputs with significant inter-class overlap \citep{wei2021fine, jeon2024semantic}. Future extensions could use Multimodal LLMs to translate visual evidence offline into explicit text profiles and contrastive rules \citep{menon2022visual, liu2023visual}, retaining our text-guided routing during online inference.


\bibliography{custom}

@inproceedings{kowsari2017hdltex,
  title={Hdltex: Hierarchical deep learning for text classification},
  author={Kowsari, Kamran and Brown, Donald E and Heidarysafa, Mojtaba and Meimandi, Kiana Jafari and Gerber, Matthew S and Barnes, Laura E},
  booktitle={2017 16th IEEE international conference on machine learning and applications (ICMLA)},
  pages={364--371},
  year={2017},
  organization={IEEE}
}

@article{lehmann2015dbpedia,
  title={Dbpedia--a large-scale, multilingual knowledge base extracted from wikipedia},
  author={Lehmann, Jens and Isele, Robert and Jakob, Max and Jentzsch, Anja and Kontokostas, Dimitris and Mendes, Pablo N and Hellmann, Sebastian and Morsey, Mohamed and Van Kleef, Patrick and Auer, S{\"o}ren and others},
  journal={Semantic web},
  volume={6},
  number={2},
  pages={167--195},
  year={2015},
  publisher={SAGE Publications Sage UK: London, England}
}

@inproceedings{mcauley2013hidden,
  title={Hidden factors and hidden topics: understanding rating dimensions with review text},
  author={McAuley, Julian and Leskovec, Jure},
  booktitle={Proceedings of the 7th ACM conference on Recommender systems},
  pages={165--172},
  year={2013}
}

@inproceedings{yin2019benchmarking,
  title={Benchmarking zero-shot text classification: Datasets, evaluation and entailment approach},
  author={Yin, Wenpeng and Hay, Jamaal and Roth, Dan},
  booktitle={Proceedings of the 2019 conference on empirical methods in natural language processing and the 9th international joint conference on natural language processing (EMNLP-IJCNLP)},
  pages={3914--3923},
  year={2019}
}

@inproceedings{bhambhoria2023simple,
  title={A simple and effective framework for strict zero-shot hierarchical classification},
  author={Bhambhoria, Rohan and Chen, Lei and Zhu, Xiaodan},
  booktitle={Proceedings of the 61st Annual Meeting of the Association for Computational Linguistics (Volume 2: Short Papers)},
  pages={1782--1792},
  year={2023}
}

@inproceedings{bongiovanni2023zero,
  title={Zero-shot taxonomy mapping for document classification},
  author={Bongiovanni, Lorenzo and Bruno, Luca and Dominici, Fabrizio and Rizzo, Giuseppe},
  booktitle={Proceedings of the 38th ACM/SIGAPP symposium on applied computing},
  pages={911--918},
  year={2023}
}

@inproceedings{paletto2024label,
  title={Label augmentation for zero-shot hierarchical text classification},
  author={Paletto, Lorenzo and Basile, Valerio and Esposito, Roberto},
  booktitle={Proceedings of the 62nd Annual Meeting of the Association for Computational Linguistics (Volume 1: Long Papers)},
  pages={7697--7706},
  year={2024}
}

@inproceedings{xia2025ensembling,
  title={Ensembling Prompting Strategies for Zero-Shot Hierarchical Text Classification with Large Language Models},
  author={Xia, Mingxuan and Jiang, Zhijie and Wang, Haobo and Zhao, Junbo and Hu, Tianlei and Chen, Gang},
  booktitle={Proceedings of the 2025 Conference on Empirical Methods in Natural Language Processing},
  pages={18200--18219},
  year={2025}
}

@inproceedings{tabatabaei2025can,
  title={Can large language models serve as effective classifiers for hierarchical multi-label classification of scientific documents at industrial scale?},
  author={Tabatabaei, Seyed Amin and Fancher, Sarah and Parsons, Michael and Askari, Arian},
  booktitle={Proceedings of the 31st International Conference on Computational Linguistics: Industry Track},
  pages={163--174},
  year={2025}
}

@inproceedings{banerjee2019hierarchical,
  title={Hierarchical transfer learning for multi-label text classification},
  author={Banerjee, Siddhartha and Akkaya, Cem and Perez-Sorrosal, Francisco and Tsioutsiouliklis, Kostas},
  booktitle={Proceedings of the 57th annual meeting of the association for computational linguistics},
  pages={6295--6300},
  year={2019}
}

@inproceedings{zhou2020hierarchy,
  title={Hierarchy-aware global model for hierarchical text classification},
  author={Zhou, Jie and Ma, Chunping and Long, Dingkun and Xu, Guangwei and Ding, Ning and Zhang, Haoyu and Xie, Pengjun and Liu, Gongshen},
  booktitle={Proceedings of the 58th annual meeting of the association for computational linguistics},
  pages={1106--1117},
  year={2020}
}

@inproceedings{chen2021hierarchy,
  title={Hierarchy-aware label semantics matching network for hierarchical text classification},
  author={Chen, Haibin and Ma, Qianli and Lin, Zhenxi and Yan, Jiangyue},
  booktitle={Proceedings of the 59th Annual Meeting of the Association for Computational Linguistics and the 11th International Joint Conference on Natural Language Processing (Volume 1: Long Papers)},
  pages={4370--4379},
  year={2021}
}

@inproceedings{xu2021hierarchical,
  title={Hierarchical multi-label text classification with horizontal and vertical category correlations},
  author={Xu, Linli and Teng, Sijie and Zhao, Ruoyu and Guo, Junliang and Xiao, Chi and Jiang, Deqiang and Ren, Bo},
  booktitle={Proceedings of the 2021 Conference on Empirical Methods in Natural Language Processing},
  pages={2459--2468},
  year={2021}
}

@inproceedings{shen2021taxoclass,
  title={TaxoClass: Hierarchical multi-label text classification using only class names},
  author={Shen, Jiaming and Qiu, Wenda and Meng, Yu and Shang, Jingbo and Ren, Xiang and Han, Jiawei},
  booktitle={Proceedings of the 2021 Conference of the North American Chapter of the Association for Computational Linguistics: Human Language Technologies},
  pages={4239--4249},
  year={2021}
}

@inproceedings{wang2022hpt,
  title={HPT: Hierarchy-aware prompt tuning for hierarchical text classification},
  author={Wang, Zihan and Wang, Peiyi and Liu, Tianyu and Lin, Binghuai and Cao, Yunbo and Sui, Zhifang and Wang, Houfeng},
  booktitle={Proceedings of the 2022 conference on empirical methods in natural language processing},
  pages={3740--3751},
  year={2022}
}

@inproceedings{wang2022incorporating,
  title={Incorporating hierarchy into text encoder: a contrastive learning approach for hierarchical text classification},
  author={Wang, Zihan and Wang, Peiyi and Huang, Lianzhe and Sun, Xin and Wang, Houfeng},
  booktitle={Proceedings of the 60th annual meeting of the association for computational linguistics (volume 1: long papers)},
  pages={7109--7119},
  year={2022}
}

@inproceedings{ji2023hierarchical,
  title={Hierarchical verbalizer for few-shot hierarchical text classification},
  author={Ji, Ke and Lian, Yixin and Gao, Jingsheng and Wang, Baoyuan},
  booktitle={Proceedings of the 61st Annual Meeting of the Association for Computational Linguistics (Volume 1: Long Papers)},
  pages={2918--2933},
  year={2023}
}

@article{chen2024retrieval,
  title={Retrieval-style in-context learning for few-shot hierarchical text classification},
  author={Chen, Huiyao and Zhao, Yu and Chen, Zulong and Wang, Mengjia and Li, Liangyue and Zhang, Meishan and Zhang, Min},
  journal={Transactions of the Association for Computational Linguistics},
  volume={12},
  pages={1214--1231},
  year={2024},
  publisher={MIT Press 255 Main Street, 9th Floor, Cambridge, Massachusetts 02142, USA~…}
}

@inproceedings{zhou2025novel,
  title={A novel negative sample generation method for contrastive learning in hierarchical text classification},
  author={Zhou, Juncheng and Zhang, Lijuan and He, Yachen and Fan, Rongli and Zhang, Lei and Wan, Jian},
  booktitle={Proceedings of the 31st International Conference on Computational Linguistics},
  pages={5645--5655},
  year={2025}
}

@article{wei2021fine,
  title={Fine-grained image analysis with deep learning: A survey},
  author={Wei, Xiu-Shen and Song, Yi-Zhe and Mac Aodha, Oisin and Wu, Jianxin and Peng, Yuxin and Tang, Jinhui and Yang, Jian and Belongie, Serge},
  journal={IEEE transactions on pattern analysis and machine intelligence},
  volume={44},
  number={12},
  pages={8927--8948},
  year={2021},
  publisher={IEEE}
}

@inproceedings{jeon2024semantic,
  title={Semantic diversity-aware prototype-based learning for unbiased scene graph generation},
  author={Jeon, Jaehyeong and Kim, Kibum and Yoon, Kanghoon and Park, Chanyoung},
  booktitle={European conference on computer vision},
  pages={379--395},
  year={2024},
  organization={Springer}
}

@article{liu2023visual,
  title={Visual instruction tuning},
  author={Liu, Haotian and Li, Chunyuan and Wu, Qingyang and Lee, Yong Jae},
  journal={Advances in neural information processing systems},
  volume={36},
  pages={34892--34916},
  year={2023}
}

@article{menon2022visual,
  title={Visual classification via description from large language models},
  author={Menon, Sachit and Vondrick, Carl},
  journal={arXiv preprint arXiv:2210.07183},
  year={2022}
}

@article{singh2025openai,
  title={Openai gpt-5 system card},
  author={Singh, Aaditya and Fry, Adam and Perelman, Adam and Tart, Adam and Ganesh, Adi and El-Kishky, Ahmed and McLaughlin, Aidan and Low, Aiden and Ostrow, AJ and Ananthram, Akhila and others},
  journal={arXiv preprint arXiv:2601.03267},
  year={2025}
}

@misc{qwen2025qwen25technicalreport,
      title={Qwen2.5 Technical Report}, 
      author={Qwen and : and An Yang and Baosong Yang and Beichen Zhang and Binyuan Hui and Bo Zheng and Bowen Yu and Chengyuan Li and Dayiheng Liu and Fei Huang and Haoran Wei and Huan Lin and Jian Yang and Jianhong Tu and Jianwei Zhang and Jianxin Yang and Jiaxi Yang and Jingren Zhou and Junyang Lin and Kai Dang and Keming Lu and Keqin Bao and Kexin Yang and Le Yu and Mei Li and Mingfeng Xue and Pei Zhang and Qin Zhu and Rui Men and Runji Lin and Tianhao Li and Tianyi Tang and Tingyu Xia and Xingzhang Ren and Xuancheng Ren and Yang Fan and Yang Su and Yichang Zhang and Yu Wan and Yuqiong Liu and Zeyu Cui and Zhenru Zhang and Zihan Qiu},
      year={2025},
      eprint={2412.15115},
      archivePrefix={arXiv},
      primaryClass={cs.CL},
      url={https://arxiv.org/abs/2412.15115}, 
}

\begin{figure*}[!t]
  \centering
  \includegraphics[width=\linewidth]{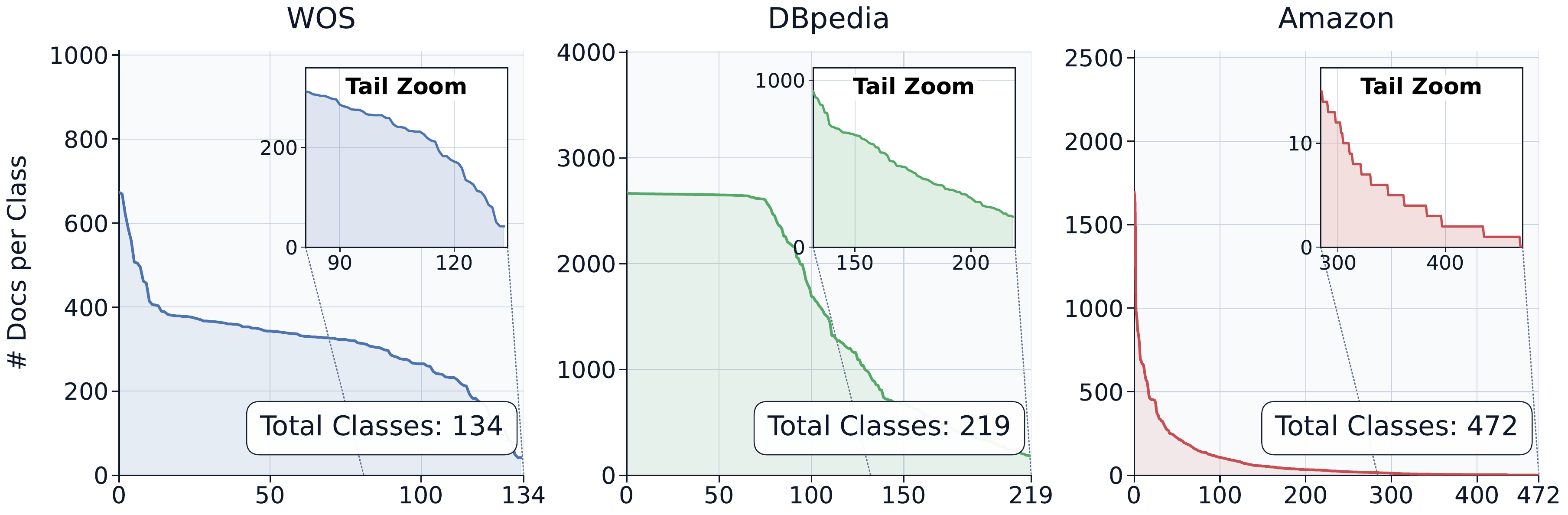}
  \caption{Number of documents available per leaf class in the \textit{Available} split, sorted by frequency. Each subplot includes a tail zoom (rightmost 40\% of classes) to highlight the low-frequency region. WOS and DBpedia exhibit relatively balanced support across leaf classes, whereas Amazon shows a substantially heavier long-tail distribution, with 161 out of 472 leaf classes (34.1\%) containing fewer than 10 training documents.}
  \label{fig:leaf_support}
\end{figure*}

\newpage

\appendix
\section{Dataset Analysis}
\label{sec:appendix_eda}
This section details the three publicly available hierarchical text classification (HTC) benchmarks used in our evaluation.
WOS~\citep{kowsari2017hdltex} consists of scientific paper abstracts from the Web of Science, labeled by research domain and sub-area. DBpedia~\citep{lehmann2015dbpedia} consists of encyclopedic articles derived from Wikipedia and is distributed under CC BY-SA 3.0. Amazon~\citep{mcauley2013hidden} consists of user-written product reviews, released for research use and published under user pseudonyms without contact or account information. All three are established public benchmarks released by their original authors, and we use the evaluation splits of~\citet{xia2025ensembling} without modification.

\begin{table}[t]
  \centering
  \caption{Class counts by hierarchy level.}
  \label{tab:data:tax}
  \resizebox{0.85\columnwidth}{!}{%
  \begin{tabular}{lccc}
    \toprule
                            & WOS  & DBpedia & Amazon \\
    \midrule
    Depth $L$               & 2    & 3       & 3      \\
    Classes at $L_1$        & 7    & 9       & 6      \\
    Classes at $L_2$        & 134  & 70      & 64     \\
    Classes at $L_3$        & --   & 219     & 472    \\
    \bottomrule
  \end{tabular}%
  }
\end{table}

\subsection{Dataset Overview}
\label{appendix_data_overview}
We first detail the structural properties of each dataset's taxonomy, with class counts per hierarchical level presented in Table~\ref{tab:data:tax}.
The datasets offer varying degrees of complexity:
WOS features a 2-level hierarchy comprising 7 top-level domains and 134 leaf classes,
whereas DBpedia spans 3 levels with 9 root, 70 mid-level, and 219 leaf nodes.
Amazon also utilizes a 3-level structure but contains the most granular label set.
While 514 leaf classes are formally defined in the Amazon taxonomy, only 472 are observed within the corpus; the remaining 42 lack associated documents, and hence are not considered.

Table~\ref{tab:data:pipeline} summarizes the document distribution across the data processing pipeline.
\textit{Total} denotes the raw corpus size, while \textit{Test} represents the held-out split reserved strictly for evaluation.
Following~\citet{xia2025ensembling}, we use their exact evaluation splits, consisting of 4,698 examples for WOS and 5,000 examples each for DBpedia and Amazon.
The \textit{Dropped} subset accounts for documents removed during pre-processing, including duplicates, out-of-taxonomy entries, and instances lacking a valid leaf label.
Finally, the \textit{Available} split comprises the remaining document pool; to prevent data leakage, this split explicitly excludes the \textit{Test} set and serves solely as the grounding corpus for HCPD's profile and rule extraction.

\begin{table}[t]
  \centering
  \renewcommand{\arraystretch}{1.00}   
  \caption{Document splits per dataset.}
  \label{tab:data:pipeline}
  \resizebox{0.76\columnwidth}{!}{%
  \begin{tabular}{lrrr}
    \toprule
                        & WOS      & DBpedia   & Amazon   \\
    \midrule
    Total               & 46{,}985 & 342{,}781 & 50{,}000 \\
    Test                &  4{,}698 &   5{,}000 &  5{,}000 \\
    Dropped             &      175 &         0 &      3{,}348 \\
    \midrule
    Available           & 42{,}112 & 337{,}781 & 41{,}652 \\
    \bottomrule
  \end{tabular}%
  }
\end{table}

\subsection{Document Distribution Across Classes}
\label{sec:document_distribution}
Figure~\ref{fig:leaf_support} illustrates the rank--count distribution of documents within the Available split per leaf class (log scale).
While WOS and DBpedia are relatively balanced, Amazon has a substantially heavier long tail, with many leaf classes containing fewer than 10 available documents, so HCPD operates there with limited grounding evidence under larger budgets.

Rather than processing the entire \textit{Available} pool, HCPD samples at most $m$ documents per leaf class, and Table~\ref{tab:data:used} reports the resulting totals: $0.65\%$ of the DBpedia pool at our default $m=10$, and at most $\sim\!16\%$ of any dataset even at $m=20$.
The long tail is visible in these counts as well, since WOS and DBpedia consume exactly $m$ documents per leaf class whereas Amazon falls short of that quota at every budget.

\begin{table}[t]
  \centering
  \renewcommand{\arraystretch}{1.1}   
  \caption{Documents actually consumed per budget $m$ (\% of available).}
  \label{tab:data:used}
  \resizebox{0.98\columnwidth}{!}{%
  \begin{tabular}{lrrr}
    \toprule
    $m$ & \multicolumn{1}{c}{WOS} & \multicolumn{1}{c}{DBpedia} & \multicolumn{1}{c}{Amazon} \\
    \midrule
    3            &   402 \,(0.95\%) &   657 \,(0.19\%) & 1{,}303 \,(3.13\%) \\
    10           & 1{,}340 \,(3.18\%) & 2{,}190 \,(0.65\%) & 3{,}673 \,(8.82\%) \\
    20           & 2{,}680 \,(6.36\%) & 4{,}380 \,(1.30\%) & 6{,}493 \,(15.59\%) \\
    \bottomrule
  \end{tabular}%
  }
\end{table}

\section{Observation Experiment Details}
\label{sec:appendix_observation_details}
This section provides experimental details regarding the motivating observations in Section~\ref{sec:observation}.

\subsection{Subtaxonomies}
\label{subsec:appendix_observation_details_datasets}
The observation experiments use three confusion-prone subtaxonomies extracted from the benchmarks described in Appendix~\ref{sec:appendix_eda}: \textit{grocery gourmet food} in \textbf{Amazon}, \textit{agent} in \textbf{DBpedia}, and \textit{medical science} plus \textit{biochemistry} in \textbf{WOS}, which is a two-level taxonomy and therefore needs two root domains to reach a comparable size.
They contain 136, 123, and 62 leaf classes, and their evaluation splits contain 443, 2,584, and 2,042 documents, respectively.
As in the main experiments (Section~\ref{sec:evaluation}), we use up to $m=10$ documents per class when extracting profiles and disambiguation rules.

\begin{table*}[!t]
\caption{Per-seed scores on all three datasets, where each seed selects a different set of sampled documents.}
\label{table:app_seeds}
\centering
\setlength{\tabcolsep}{4pt}
\resizebox{\textwidth}{!}{
\begin{tabular}{c|cc|cc|cc|cc|cc|cc}
\toprule
 & \multicolumn{6}{c|}{\textit{GPT-5.4-mini}} & \multicolumn{6}{c}{\textit{Qwen2.5-32B-Instruct}} \\
\cmidrule(lr){2-7} \cmidrule(lr){8-13}
 & \multicolumn{2}{c|}{\textbf{TD}} & \multicolumn{2}{c|}{\textbf{TD} + \textbf{Prof.}} & \multicolumn{2}{c|}{\textbf{TD} + \textbf{Prof.} + \textbf{Dis.}} & \multicolumn{2}{c|}{\textbf{TD}} & \multicolumn{2}{c|}{\textbf{TD} + \textbf{Prof.}} & \multicolumn{2}{c}{\textbf{TD} + \textbf{Prof.} + \textbf{Dis.}} \\
\cmidrule(lr){2-3} \cmidrule(lr){4-5} \cmidrule(lr){6-7} \cmidrule(lr){8-9} \cmidrule(lr){10-11} \cmidrule(lr){12-13}
 & Micro-F1 & Macro-F1 & Micro-F1 & Macro-F1 & Micro-F1 & Macro-F1 & Micro-F1 & Macro-F1 & Micro-F1 & Macro-F1 & Micro-F1 & Macro-F1 \\
\midrule
\multicolumn{13}{l}{\textit{WOS}} \\
\midrule
$s_1$ & 65.50 & 56.07 & 70.10 & 61.23 & \textbf{71.07} & \textbf{62.01} & 65.82 & 55.42 & 69.38 & 58.77 & \textbf{70.30} & \textbf{60.15} \\
$s_2$ & 66.10 & 56.19 & 71.90 & 63.29 & \textbf{72.69} & \textbf{64.09} & 65.95 & 55.53 & 69.69 & 59.49 & \textbf{70.86} & \textbf{60.71} \\
$s_3$ & 66.28 & 56.51 & 70.35 & 61.01 & \textbf{71.17} & \textbf{61.92} & 66.25 & 55.88 & 69.56 & 59.00 & \textbf{70.24} & \textbf{60.22} \\
\cmidrule{1-13}
Mean $\pm$ Std & 65.96 $\pm$ 0.41 & 56.26 $\pm$ 0.23 & 70.78 $\pm$ 0.98 & 61.84 $\pm$ 1.26 & \textbf{71.64 $\pm$ 0.91} & \textbf{62.67 $\pm$ 1.23} & 66.01 $\pm$ 0.22 & 55.61 $\pm$ 0.24 & 69.54 $\pm$ 0.16 & 59.09 $\pm$ 0.37 & \textbf{70.47 $\pm$ 0.34} & \textbf{60.36 $\pm$ 0.31} \\
\midrule
\multicolumn{13}{l}{\textit{DBpedia}} \\
\midrule
$s_1$ & 90.51 & 82.41 & 95.28 & 90.81 & \textbf{95.94} & \textbf{91.86} & 87.33 & 78.27 & 93.46 & 88.30 & \textbf{94.67} & \textbf{90.26} \\
$s_2$ & 90.89 & 82.45 & 95.48 & \textbf{91.43} & \textbf{95.95} & 90.97 & 87.29 & 78.14 & 94.13 & 89.45 & \textbf{94.84} & \textbf{90.82} \\
$s_3$ & 90.91 & 82.55 & 95.37 & 90.24 & \textbf{95.69} & \textbf{90.67} & 87.30 & 77.88 & 93.38 & 87.44 & \textbf{94.69} & \textbf{89.93} \\
\cmidrule{1-13}
Mean $\pm$ Std & 90.77 $\pm$ 0.23 & 82.47 $\pm$ 0.07 & 95.38 $\pm$ 0.10 & 90.83 $\pm$ 0.60 & \textbf{95.86 $\pm$ 0.15} & \textbf{91.17 $\pm$ 0.62} & 87.31 $\pm$ 0.02 & 78.10 $\pm$ 0.20 & 93.66 $\pm$ 0.41 & 88.40 $\pm$ 1.01 & \textbf{94.73 $\pm$ 0.09} & \textbf{90.34 $\pm$ 0.45} \\
\midrule
\multicolumn{13}{l}{\textit{Amazon}} \\
\midrule
$s_1$ & 67.65 & 32.42 & 70.96 & 37.27 & \textbf{71.35} & \textbf{38.05} & 62.91 & 27.53 & 67.32 & 32.08 & \textbf{67.39} & \textbf{32.96} \\
$s_2$ & 67.36 & 31.72 & 71.25 & 37.67 & \textbf{71.90} & \textbf{38.76} & 62.85 & 27.69 & 67.14 & 31.02 & \textbf{67.17} & \textbf{31.72} \\
$s_3$ & 67.53 & 31.63 & 70.53 & 36.57 & \textbf{71.03} & \textbf{37.13} & 62.68 & 27.47 & 67.33 & 31.36 & \textbf{67.44} &          \textbf{32.69} \\
\cmidrule{1-13}                                                             Mean $\pm$ Std & 67.51 $\pm$ 0.15 & 31.92 $\pm$ 0.43 & 70.91 $\pm$ 0.36 & 37.17 $\pm$ 0.56 & \textbf{71.43 $\pm$ 0.44} & \textbf{37.98 $\pm$ 0.82} & 62.81 $\pm$ 0.12 & 27.56 $\pm$ 0.11 & 67.26 $\pm$ 0.11 & 31.49 $\pm$ 0.54 & \textbf{67.33 $\pm$ 0.14} & \textbf{32.46 $\pm$ 0.65} \\
\bottomrule
\end{tabular}
}
\end{table*}

\subsection{Evaluated Methods}
\label{subsec:appendix_observation_details_methods}
We compare two classifiers over the same candidate set: an embedding-based classifier that encodes the document and each candidate string with \texttt{text-embedding-3-small} and predicts the highest cosine similarity, and an LLM-based classifier that gives \texttt{gpt-5.4-mini} the document with the full candidate list and asks it to select one path (Figure~\ref{subfig:appendix_inference_path_prompt}).
Both read a candidate in the same form, determined by the configuration:
\begin{itemize}
    \item \textbf{Non-profile configurations:} Each candidate root-to-leaf path is represented simply as a comma-separated hierarchy string (e.g., \texttt{"A, B, C"}).
    \item \textbf{Profile-enhanced configurations:} The descriptive profile text is appended directly to its corresponding path sequence using the format: \texttt{"A, B, C:\textbackslash n[profile]"}.
\end{itemize}
We evaluate five configurations; in Figure~\ref{fig:observation_plots}, hatched bars denote the embedding-based classifier and solid bars the LLM-based one.

\begin{enumerate}
    \item \textbf{Path only:} Relies on the taxonomy alone, matching documents against raw root-to-leaf path strings.

    \item \textbf{+ Profile(Taxo):} Adds profiles written from taxonomy context alone --- the target class, its ancestor path, and its sibling names --- via the taxonomy-only variant of Figure~\ref{subfig:appendix_profile_leaf_prompt}, with no grounding in data.

    \item \textbf{+ Few-shot:} Inserts the sampled documents verbatim as in-context examples instead of a profile. It uses exactly the documents the data-driven profiles are distilled from, so the comparison isolates the distillation step rather than the amount of supervision.

    \item \textbf{+ Profile(Data):} Replaces the taxonomy-written descriptions with profiles synthesised from those same documents via Figure~\ref{subfig:appendix_profile_leaf_prompt}.

    \item \textbf{+ Profile(Data) + Disam:} Adds a second-stage rerank. Directional confusions measured offline on the profile predictions yield pairwise rules, and at inference the LLM receives the document, the tentative path, and its top confusion-prone alternatives together with their rules, and returns the final path (Figure~\ref{subfig:appendix_inference_path_prompt}).
\end{enumerate}
Few-shot and disambiguation are applied only to the LLM-based classifier, as both are read as text at inference time.

\section{Metrics}
\label{app:metrics}

We treat HTC as a multi-label problem over the $L$ levels of the taxonomy ($L=2$ for WOS, $L=3$ for DBpedia and Amazon).
For document $i$, let $T_i$ be its set of gold labels and $P_i$ its set of predicted labels; gold paths are always complete, so $|T_i| = L$.
Writing $\mathrm{TP}_i = |P_i \cap T_i|$, the three metrics over $N$ documents and the $C$ classes at all levels of the taxonomy are
\begin{align}
\text{Micro-F1} &= \frac{2\sum_i \mathrm{TP}_i}{\sum_i \left(|P_i| + |T_i|\right)}, \\
\text{Macro-F1} &= \frac{1}{C}\sum_{c=1}^{C} \text{F1}_c, \\
\text{Example-F1} &= \frac{1}{N}\sum_{i=1}^{N} \frac{2\,\mathrm{TP}_i}{|P_i| + |T_i|}.
\end{align}
Micro-F1 is thus the average of the per-document scores weighted by $|P_i| + |T_i|$, whereas Example-F1 weights every document equally.
Since $|T_i| = L$ is fixed, the two coincide exactly when $|P_i|$ is the same for every document, that is, when every prediction is a complete path.
Top-down inference selects one of the candidates enumerated at each level, so $|P_i| = L$ always holds and the two metrics agree.
Under \textbf{w/o TD}, the whole path is generated in a single response, and a level whose text matches no candidate label leaves $|P_i| < L$, which is the only reason the two differ in our tables.

\section{Implementation Details}
\label{sec:implementation}
We evaluate HCPD on two backbones: the closed-source GPT-5.4-mini~\citep{singh2025openai}, the mid-sized instruction-following model of its provider's GPT-5.4 series, accessed through the API as \texttt{gpt-5.4-mini} with a 272k input-token limit, and the open-source Qwen2.5-32B-Instruct.
The latter is served with vLLM 0.8.4 under tensor parallelism on eight NVIDIA A100 80GB GPUs, with a 131k context window obtained by YaRN scaling of its native 32k window.
We use the provider's default decoding temperature for both backbones and forward the run seed to the API so that decoding is reproducible where the endpoint supports it; requests use at most 25 concurrent workers.
All baselines use the default configurations of their papers, and all methods are scored by the same code on the same evaluation split, following~\citet{xia2025ensembling}.
Both backbones are publicly available under their respective terms (Qwen2.5: Apache 2.0; GPT-5.4-mini: proprietary, accessed through its provider's API under the applicable terms of service).
We use Python 3.12.7, \texttt{openai} 2.32.0, scikit-learn 1.5.1, NumPy 1.26.4, and pandas 2.2.2.
We will release our code, every prompt template, and the class profiles and disambiguation rules generated for each dataset and backbone.

\section{Additional Results}                  
\label{sec:appendix_additional}

\subsection{Per-Seed Scores}
\label{subsec:appendix_seeds}
Table~\ref{table:app_seeds} extends the per-seed results of Section~\ref{subsec:analysis} to all three datasets.
Both components improve Micro-F1 on every dataset, seed, and backbone; the only drop is in Macro-F1 when \textbf{Dis.} is added on DBpedia with GPT-5.4-mini under $s_2$ (91.43 to 90.97).
On Amazon the gain from \textbf{Dis.} appears mainly in Macro-F1, since its long tail places the confusions it resolves among infrequent classes, and Micro-F1 never drops: the rare classes are recovered without giving up accuracy on the frequent head.
On DBpedia, the easiest of the three datasets, GPT-5.4-mini already produces strong profiles and reaches 95.4 Micro-F1 without any rules, leaving little room for refinement and a slight Macro-F1 dip at one seed; the same refinement still gives a clear gain with Qwen2.5-32B-Instruct.

\begin{table*}[!t]
\caption{Class profiles versus few-shot examples with \textbf{Qwen2.5-32B-Instruct}, in the same format as Table~\ref{table:eval_fewshot}. A dash marks a prompt that exceeds the 131k context of the backbone.}
\label{table:app_fewshot_qwen}
\centering
\setlength{\tabcolsep}{5pt}
\resizebox{1.0\textwidth}{!}{
\begin{tabular}{ll|ccc|ccc|ccc}
\toprule
\multicolumn{2}{c|}{\multirow{2}{*}{Method}} & \multicolumn{3}{c|}{\textbf{WOS}} & \multicolumn{3}{c|}{\textbf{DBpedia}} & \multicolumn{3}{c}{\textbf{Amazon}} \\
\cline{3-11}
\multicolumn{2}{c|}{} & Micro-F1 & Macro-F1 & Input tokens & Micro-F1 & Macro-F1 & Input tokens & Micro-F1 & Macro-F1 & Input tokens \\
\midrule
\multirow{5}{*}{\textbf{w/o TD}} & Few-shot ($m{=}3$) & -- & -- & -- & -- & -- & -- & -- & -- & -- \\
& Few-shot ($m{=}10$) & -- & -- & -- & -- & -- & -- & -- & -- & -- \\
& Profile ($m{=}3$) & 66.67 & 56.44 & 13.9k & \underline{91.35} & 83.11 & 23.5k & \underline{58.63} & \underline{25.18} & 56.2k \\
& Profile ($m{=}10$) & \underline{67.23} & \underline{57.42} & 13.1k & 91.25 & \underline{83.36} & 22.8k & 58.22 & 24.79 & 58.5k \\
& Profile ($m{=}20$) & \textbf{67.49} & \textbf{57.47} & 12.9k & \textbf{91.44} & \textbf{83.64} & 22.0k & \textbf{58.82} & \textbf{25.82} & 54.8k \\
\midrule
\multirow{5}{*}{\textbf{TD}} & Few-shot ($m{=}3$) & 68.68 & \underline{58.85} & 91.8k & 88.49 & 81.39 & 46.6k & 65.68 & 29.98 & 32.2k \\
& Few-shot ($m{=}10$) & -- & -- & -- & 88.41 & 81.98 & 139.2k & 65.49 & 30.85 & 96.1k \\
& Profile ($m{=}3$) & \underline{69.53} & \textbf{58.96} & 9.6k & \textbf{93.55} & \underline{88.14} & 5.8k & 66.43 & 30.89 & 7.0k \\
& Profile ($m{=}10$) & 69.38 & 58.77 & 9.0k & \underline{93.46} & \textbf{88.30} & 5.6k & \underline{67.32} & \underline{32.08} & 7.2k \\
& Profile ($m{=}20$) & \textbf{69.54} & 58.76 & 8.7k & 93.27 & 87.05 & 5.3k & \textbf{67.83} & \textbf{32.56} & 7.1k \\
\bottomrule
\end{tabular}
}
\end{table*}

\begin{table*}[!t]
\caption{The step from \textbf{TD}+\textbf{Prof.} to \textbf{TD}+\textbf{Prof.}+\textbf{Dis.}, split into the confusion-prone alternatives that form the refined candidate set and the disambiguation rules supplied for them. Best in \textbf{bold}, second best \underline{underlined}. Mean over the same three seeds as Tables~\ref{table:eval_main_gpt} and~\ref{table:eval_main_qwen}.}
\label{table:eval_reselection}
\centering
\setlength{\tabcolsep}{5pt}
\resizebox{0.9\textwidth}{!}{
\begin{tabular}{l|cc|cc|cc}
\toprule
\multirow{2}{*}{Setting} & \multicolumn{2}{c|}{\textbf{WOS}} & \multicolumn{2}{c|}{\textbf{DBpedia}} & \multicolumn{2}{c}{\textbf{Amazon}} \\
\cmidrule(lr){2-3} \cmidrule(lr){4-5} \cmidrule(lr){6-7}
 & Micro-F1 & Macro-F1 & Micro-F1 & Macro-F1 & Micro-F1 & Macro-F1 \\
\midrule
\multicolumn{7}{l}{\textit{GPT-5.4-mini}} \\
\midrule
\textbf{TD}+\textbf{Prof.} & 70.78 & 61.84 & 95.38 & 90.83 & 70.91 & 37.17 \\
\quad + confusion-prone alternatives & \underline{71.31} & \underline{62.35} & \underline{95.82} & \textbf{91.17} & \textbf{71.51} & \textbf{38.16} \\
\quad + disambiguation rules ($=$ \textbf{Dis.}) & \textbf{71.64} & \textbf{62.67} & \textbf{95.86} & \textbf{91.17} & \underline{71.43} & \underline{37.98} \\
\midrule
\multicolumn{7}{l}{\textit{Qwen2.5-32B-Instruct}} \\
\midrule
\textbf{TD}+\textbf{Prof.} & 69.54 & 59.09 & 93.66 & 88.40 & \underline{67.26} & 31.49 \\
\quad + confusion-prone alternatives & \underline{70.13} & \underline{60.01} & \underline{94.56} & \underline{90.01} & 67.12 & \underline{32.33} \\
\quad + disambiguation rules ($=$ \textbf{Dis.}) & \textbf{70.47} & \textbf{60.36} & \textbf{94.73} & \textbf{90.34} & \textbf{67.33} & \textbf{32.46} \\
\bottomrule
\end{tabular}
}
\end{table*}

\subsection{Class Profiles versus Few-shot with Qwen2.5-32B-Instruct}
\label{subsec:appendix_fewshot_qwen}
Table~\ref{table:eval_fewshot} compares profiles and few-shot examples with GPT-5.4-mini; Table~\ref{table:app_fewshot_qwen} repeats it with Qwen2.5-32B-Instruct.
The contrast is sharper on the smaller backbone: on DBpedia, profiles reach 93.46 Micro-F1 with 5.6k input tokens per document while few-shot reaches 88.41 with 139.2k at the same $m{=}10$.
Raising $m$ from 3 to 10 does not help few-shot here, whereas the few-shot prompt \textbf{w/o TD} does not fit the 131k context of this backbone at any $m$.

\subsection{Effect of the Refined Candidate Set and the Rules}
\label{subsec:appendix_reselection}
Tables~\ref{table:eval_main_gpt} and~\ref{table:eval_main_qwen} go from \textbf{TD}+\textbf{Prof.} to \textbf{TD}+\textbf{Prof.}+\textbf{Dis.} in one step, but \textbf{Dis.} changes two things: it adds the confusion-prone alternatives of each leaf candidate to form the refined candidate set, and it supplies the disambiguation rules for those alternatives.
Table~\ref{table:eval_reselection} splits that step in two, classifying the document again over the refined candidate set with the rule block left empty, and then with the rules as well, which is the full method.
Most of the gain comes from the alternatives: they raise Micro-F1 by $0.44$ to $0.91$ on five of the six dataset--backbone pairs.
The rules add a smaller amount on top, between $-0.09$ and $0.33$ Micro-F1, and they are what makes the difference on the two Qwen2.5-32B-Instruct columns where the alternatives alone fall short.
Two cells run the other way and both are small: the alternatives cost $0.14$ Micro-F1 on Amazon with Qwen2.5-32B-Instruct, and the rules cost $0.09$ there with GPT-5.4-mini.
The full step is nonetheless best or tied in 10 of the 12 cells, so we keep both.

\subsection{Disambiguation Rule Statistics}
\label{subsec:appendix_rules}
One rule is generated per confused ordered pair, so the \textit{Rules} rows of Table~\ref{tab:cost:offline} also report how many disambiguation rules each dataset yields: 360, 118, and 1{,}096 on WOS, DBpedia, and Amazon with GPT-5.4-mini, and 384, 137, and 1{,}303 with Qwen2.5-32B-Instruct.
A pair enters the set only if it was actually confused when the sampled documents were classified with their profiles alone, so the count follows how hard a dataset is rather than how large its taxonomy is: DBpedia has 219 leaf classes yet yields the fewest rules, while WOS and Amazon average two to three per leaf class.
Qwen2.5-32B-Instruct produces slightly more rules on every dataset, consistent with its lower accuracy before disambiguation (Tables~\ref{table:eval_main_gpt} and~\ref{table:eval_main_qwen}).

\begin{table}[t]
  \centering
  \caption{Offline cost of building the class profiles and disambiguation rules, once per taxonomy and corpus. Qwen2.5-32B-Instruct is served locally, so no monetary cost is reported for it.}
  \label{tab:cost:offline}
  \resizebox{\columnwidth}{!}{%
  \begin{tabular}{llrrrrr}
    \toprule
    & & \multicolumn{3}{c}{\textbf{GPT-5.4-mini}} & \multicolumn{2}{c}{\textbf{Qwen2.5-32B}} \\
    \cmidrule(lr){3-5} \cmidrule(lr){6-7}
    & & Calls & In-tok & Cost (\$) & Calls & In-tok \\
    \midrule
    \multirow{4}{*}{WOS}
    & Profiles   &    141 &  0.41M &  0.38 &    141 &  0.42M \\
    & Confusions & 4{,}006 & 18.71M &  6.88 & 3{,}951 & 11.93M \\
    & Rules      &    360 &  2.17M &  1.75 &    384 &  2.37M \\
    \cmidrule{2-7}
    & Total      & 4{,}507 & 21.29M &  9.00 & 4{,}476 & 14.73M \\
    \midrule
    \multirow{4}{*}{DBpedia}
    & Profiles   &    298 &  0.38M &  0.40 &    298 &  0.40M \\
    & Confusions & 8{,}025 & 14.73M &  8.60 & 8{,}666 & 12.14M \\
    & Rules      &    118 &  0.43M &  0.40 &    137 &  0.52M \\
    \cmidrule{2-7}
    & Total      & 8{,}441 & 15.54M &  9.41 & 9{,}101 & 13.06M \\
    \midrule
    \multirow{4}{*}{Amazon}
    & Profiles   &    542 &  0.49M &  0.61 &    542 &  0.50M \\
    & Confusions & 14{,}686 & 33.26M & 19.88 & 14{,}740 & 28.09M \\
    & Rules      & 1{,}096 &  2.34M &  2.72 & 1{,}303 &  2.80M \\
    \cmidrule{2-7}
    & Total      & 16{,}324 & 36.09M & 23.21 & 16{,}585 & 31.38M \\
    \bottomrule
  \end{tabular}%
  }
\end{table}

\section{Computational Cost}
\label{sec:appendix_cost}
We separate the one-time cost of building profiles and rules from the recurring cost of classifying documents, for GPT-5.4-mini and for Qwen2.5-32B-Instruct. Calls and tokens of HCPD are counted from the responses of the runs reported in this paper, averaged over the three seeds of Tables~\ref{table:eval_main_gpt} and~\ref{table:eval_main_qwen}; those of HiEPS, and all latencies, are measured in a separate run over the first documents of each evaluation set.
Since Qwen2.5-32B-Instruct is served locally, we report calls and tokens for it but no monetary cost.
Within a table, per-step figures are rounded independently, so a column may differ from its printed total in the last digit.

\paragraph{Offline cost.}
Building the rules takes three steps: generating a profile for every class, classifying the sampled documents with those profiles to observe confusions, and generating a pairwise rule for each observed confusion.
The confusion step classifies each sampled document with profiles alone and without disambiguation, so it spends at most $L+1$ calls per document --- one selection per level and one final selection among the surviving leaves --- rather than the $L+2$ of the full pipeline.
It is nonetheless the dominant term, accounting for 76\%, 91\%, and 86\% of the offline cost on WOS, DBpedia, and Amazon (Table~\ref{tab:cost:offline}); with Qwen2.5-32B-Instruct the counts are close to the same and the step carries 81--93\% of the input tokens.
This cost is paid once per taxonomy and corpus.

\begin{table}[t]
  \centering
  \caption{Online cost of classifying one document with GPT-5.4-mini. Latency is measured with all calls that do not depend on each other issued in parallel.}
  \label{tab:cost:online}
  \resizebox{0.95\columnwidth}{!}{%
  \begin{tabular}{llrrrrr}
    \toprule
    & & Calls & \multicolumn{2}{c}{Input tokens} & Cost & Latency \\
    \cmidrule(lr){4-5}
    & & /doc & /doc & /call & (\$/doc) & (s/doc) \\
    \midrule
    \multirow{2}{*}{WOS}     & HiEPS & 10.00 &  8{,}520 &   852 & 0.0068 & 1.66 \\
                             & HCPD  &  4.07 & 20{,}354 & 4{,}999 & 0.0088 & 3.34 \\
    \cmidrule{1-7}
    \multirow{2}{*}{DBpedia} & HiEPS & 11.96 & 11{,}606 &   970 & 0.0065 & 2.36 \\
                             & HCPD  &  4.53 &  9{,}061 & 1{,}998 & 0.0053 & 3.06 \\
    \cmidrule{1-7}
    \multirow{2}{*}{Amazon}  & HiEPS &  9.96 & 18{,}640 & 1{,}871 & 0.0055 & 2.52 \\
                             & HCPD  &  4.99 & 15{,}132 & 3{,}034 & 0.0094 & 3.84 \\
    \bottomrule
  \end{tabular}%
  }
\end{table}

\begin{table}[t]
  \centering
  \caption{Online cost of classifying one document with Qwen2.5-32B-Instruct, served locally on eight A100 GPUs. Latency is the median over 100 documents, with the calls that do not depend on each other issued in parallel.}
  \label{tab:cost:online_qwen}
  \resizebox{0.95\columnwidth}{!}{%
  \begin{tabular}{llrrrrr}
    \toprule
    & & Calls & \multicolumn{2}{c}{Input tokens} & Cost & Latency \\
    \cmidrule(lr){4-5}
    & & /doc & /doc & /call & (\$/doc) & (s/doc) \\
    \midrule
    \multirow{2}{*}{WOS}     & HiEPS & 10.00 &  8{,}936 &     894 & -- & 1.29 \\
                             & HCPD  &  3.97 & 13{,}400 & 3{,}373 & -- & 1.91 \\
    \cmidrule{1-7}
    \multirow{2}{*}{DBpedia} & HiEPS & 11.56 & 12{,}071 & 1{,}044 & -- & 0.57 \\
                             & HCPD  &  4.87 &  7{,}754 & 1{,}591 & -- & 1.35 \\
    \cmidrule{1-7}
    \multirow{2}{*}{Amazon}  & HiEPS & 9.89 & 19{,}217 & 1{,}943 & -- & 0.63 \\
                             & HCPD  &  5.03 & 13{,}505 & 2{,}687 & -- & 2.19 \\
    \bottomrule
  \end{tabular}%
  }
\end{table}

\paragraph{Online cost.}
The two methods spend their budget differently: HiEPS prompts with class names only, so each call is light, but it queries the model once per prompting strategy in its ensemble; HCPD issues one selection call per taxonomy level, one final selection among the surviving leaves, and one disambiguation call, each carrying the profiles of the classes under consideration.
HCPD therefore makes $L+2$ calls per document against 10 to 12 for HiEPS, and carries 2.0--5.0k input tokens per call against 0.9--1.9k, costing 0.8 to 1.7 times as much per document while staying below one cent throughout (Table~\ref{tab:cost:online}).
The measured averages fall below $L+2$ on DBpedia and Amazon, where a level whose candidate set already fits within the beam needs no selection call and the final selection is skipped when the beam collapses to a single leaf, and slightly above it on WOS, where a response that cannot be parsed into valid candidates is re-prompted.
The two methods also differ in how much of this work can overlap.
HiEPS must run every strategy in its ensemble, since the label is a vote over their outputs, but none reads another's answer, so all are issued at once and a document costs the time of the slowest.
A top-down search cannot overlap this way, as the candidates at one level are the children of those retained above, so HCPD is 1.3--2.0$\times$ slower per document, the main cost of decomposing the problem by level.
Table~\ref{tab:cost:online_qwen} repeats the comparison on Qwen2.5-32B-Instruct, where the call counts of both methods match those on GPT-5.4-mini.
Local serving makes every call faster, so both methods classify a document in under 2.2 seconds, and the gap between them widens to 1.5--3.5$\times$: a short HiEPS call returns in a fraction of a second, so the sequential levels of HCPD account for a larger share of its time.

\section{Use of AI Assistant}
\label{sec:appendix_ai_assistant}
We used commercial AI assistants, including OpenAI GPT, Google Gemini, and Anthropic Claude, as auxiliary tools during the research and writing process. These systems were used primarily for implementation support (e.g., coding assistance and debugging), language polishing, and improving clarity of presentation.
All core research ideas, methodological decisions, experimental designs, analyses, and scientific claims were developed and validated by the authors. The authors take full responsibility for the contents and conclusions of this work.

\section{Potential Risks}
\label{sec:appendix_risks}
HCPD derives profiles and rules from a small sample, so any bias in that sample is distilled into explicit text and applied to every subsequent document, and some LLM-generated rules may not generalize beyond the sample.
Making the criteria explicit is also a mitigation, since they are human-readable text that can be inspected or edited before deployment, unlike criteria encoded in model parameters.
As with any LLM-based classifier, predictions should not be treated as authoritative where a misclassification carries material consequences.

\section{Data and Privacy Considerations}
\label{sec:appendix_privacy}
We evaluate exclusively on public benchmarks (WOS, DBpedia, and Amazon) curated and released by their original authors, using the evaluation splits of~\citet{xia2025ensembling} without modification.
We collect, annotate, and release no new corpus, and we performed no processing aimed at identifying individuals or inferring sensitive attributes; any remaining concerns regarding personally identifiable information or offensive content are governed by the curation policies of the source benchmarks.
The artifacts we release describe classes rather than individual documents, so they do not reproduce the source text.

\section{LLM Prompts}
\label{sec:appendix_prompts}
Five prompts cover every LLM call in this paper: three in the offline phase for profile and rule extraction (Figures~\ref{fig:appendix_profile_extraction_prompts} and \ref{fig:appendix_rule_extraction_prompt}) and two at inference for top-down level-wise and flat taxonomy-path selection (Figure~\ref{fig:appendix_inference_prompts}).
We reproduce them as the pipeline renders them, with the placeholders and conditional blocks left in place, so a setting can be read off as the subset of blocks it fills rather than as a separate prompt.
The same prompts were used across both backbones without modification.

\section{Examples of Generated Profiles and Disambiguation Rules}
\label{sec:appendix_examples}
We provide examples of the class profiles and disambiguation rules extracted with GPT-5.4-mini at $m=10$ under the seed reported throughout the paper.
The classes shown are those the paper discusses by name, so a reader can check the text of the profiles and rules behind the confusions analysed in Sections~\ref{sec:observation} and~\ref{subsec:directional}.
Class profiles are in Tables~\ref{table:profiles_wos},~\ref{table:profiles_dbpedia}, and~\ref{table:profiles_amazon}, one per dataset and covering every level of its taxonomy, and disambiguation rules in Table~\ref{table:disambiguation_rules}.

\begin{figure*}[ht!]
    \centering
    \begin{subfigure}{\textwidth}
    \begin{promptbox}{(a) Rule Extraction --- Class Profile (Leaf)}
    You are given a sample of documents from one category. The sample is not the whole category --- profile the category itself, so the profile also covers members the sample happens to miss. \\

    The profile will be handed to a classifier that must pick this category over its closest neighbours, so pack it with what discriminates: name the kind of thing the members are, lay out the concrete scope using the sample's own key terms and vocabulary, and state explicitly what separates this category from the ones it would most easily be mistaken for. \\

    {[}Documents{]} \\
    \{\{ doc\_section \}\} \\

    Write the profile as one compact flowing text of at most 70 words. No preamble, no bullets.
    \end{promptbox}
    \phantomcaption
    \label{subfig:appendix_profile_leaf_prompt}
    \end{subfigure}

    \vspace{3mm}

    \begin{subfigure}{\textwidth}
    \begin{promptbox}{(b) Rule Extraction --- Class Profile (Non-leaf)}
    You are given profiles of several sub-categories that all belong to the same parent category. \\

    Build a class profile for this parent category. Infer from the sub-category profiles what kind of high-level class this is --- a domain, discipline, product line, entity type, or another coherent grouping --- and pitch the profile at that level. \\

    {[}Sub-category profiles{]} \\
    \{\{ children\_info \}\} \\

    Write two bullets. Each bullet is a short noun phrase, not a sentence. No preamble, no explanation. \\

    Format: \\
    - \textless the general kind of thing this parent covers --- name the type plainly, without narrowing it to any one sub-category\textgreater \\
    - \textless what sub-groups it contains, in their own terms\textgreater
    \end{promptbox}
    \phantomcaption
    \label{subfig:appendix_profile_nonleaf_prompt}
    \end{subfigure}

    \caption{Class profile extraction prompts. (a) Leaf class profile. For Profile(Taxo) (Appendix~\ref{sec:appendix_observation_details}), a variant of this prompt receives the class name, its root-to-parent path, and its sibling names in place of the documents. (b) Non-leaf class profile, synthesized from the profiles of its children.}
    \label{fig:appendix_profile_extraction_prompts}
\end{figure*}

\begin{figure*}[ht!]
    \centering
    \begin{promptbox}{Rule Extraction --- Disambiguation Rule}
    You are analyzing why Category A is often misclassified as Category B. \\

    Write a single concise paragraph that helps distinguish Category A from Category B. \\

    {[}Category A Profile{]} \\
    \{\{ desc\_gt \}\} \\

    {[}Category A Documents{]} \\
    \{\{ docs\_gt \}\} \\

    {[}Category B Profile{]} \\
    \{\{ desc\_pred \}\} \\

    {[}Category B Documents{]} \\
    \{\{ docs\_pred \}\} \\

    Use 3--5 clear perspectives. For each perspective, write one short sentence that directly contrasts Category A and Category B (e.g., ``Category A ..., whereas Category B ...''). \\
    Ground your comparisons in concrete concepts or terminology that actually appear in each category's documents, rather than high-level or generic descriptions. \\
    Describe what each category's products and documents are, not the benefits or outcomes they promise. \\
    Base each contrast on characteristics that recur across the documents, not on details that appear in only a single document.  \\

    Write only the paragraph as a plain string.
    \end{promptbox}
    \caption{Disambiguation-rule extraction. Category A is the ground-truth class $c$ and Category B the class $c'$ it was mispredicted as, so the rule is always written from the side of $c'$, the class that absorbed $c$.}
    \label{fig:appendix_rule_extraction_prompt}

\end{figure*}

\clearpage

\begin{figure*}[ht!]
    \centering
    \begin{subfigure}{\textwidth}
    \begin{promptbox}{(a) Inference --- Top-down Selection and Disambiguation}
    \{\% if dataset == 'wos' \%\} \\
    You will be provided with an academic abstract, and please select exactly \{\{ k \}\} most relevant domain categories from the following candidates: [\{\{ candidates\_str \}\}]. \\
    \{\% elif dataset == 'amazon' \%\} \\
    You will be provided with a product review, and please select exactly \{\{ k \}\} most relevant product categories from the following candidates: [\{\{ candidates\_str \}\}]. \\
    \{\% elif dataset == 'dbpedia' \%\} \\
    You will be provided with a Wikipedia article, and please select exactly \{\{ k \}\} most relevant categories from the following candidates: [\{\{ candidates\_str \}\}]. \\
    \{\% endif \%\} \\
    Put the most relevant ones first. \\

    \{\% if desc\_block \%\} \\
    Below are descriptions for each class: \\
    \{\{ desc\_block \}\} \\
    \{\% endif \%\} \\

    \{\% if disambiguation\_rules \%\} \\
    Criteria to distinguish between easily confused candidates: \\
    \{\{ disambiguation\_rules \}\} \\

    A first pass over the full taxonomy already chose: \{\{ stage1\_prediction \}\} \\
    The candidates above are that choice, the rest of its beam, and the classes it is most often confused with. \\
    Keep it unless the criteria above show one of the others fits better. \\
    \{\% endif \%\} \\

    Output ONLY the category names as a comma-separated list, nothing else. \\
    Example: class 1, class 2, ...
    \end{promptbox}
    \phantomcaption
    \label{subfig:appendix_inference_td_prompt}
    \end{subfigure}

    \vspace{3mm} 

    \begin{subfigure}{\textwidth}
    \begin{promptbox}{(b) Inference --- Flat Selection and Disambiguation (w/o TD)}
    \{\% if dataset == 'wos' \%\} \\
    You will be provided with an academic abstract, and please select its domain type from the following taxonomy paths: [\{\{ candidates\_str \}\}]. \\
    \{\% elif dataset == 'amazon' \%\} \\
    You will be provided with an Amazon product review, and please select its product type from the following taxonomy paths: [\{\{ candidates\_str \}\}]. \\
    \{\% elif dataset == 'dbpedia' \%\} \\
    You will be provided with a Wikipedia article, and please select its type from the following taxonomy paths: [\{\{ candidates\_str \}\}]. \\
    \{\% endif \%\} \\
    Just give the taxonomy path as shown in the provided list. \\

    \{\% if desc\_block \%\} \\
    Below are descriptions for each class: \\
    \{\{ desc\_block \}\} \\
    \{\% endif \%\} \\

    \{\% if disambiguation\_rules \%\} \\
    Criteria to distinguish between easily confused candidates: \\
    \{\{ disambiguation\_rules \}\} \\

    A first pass over the full taxonomy already chose: \{\{ stage1\_prediction \}\} \\
    The candidates above are that choice plus the classes it is most often confused with. \\
    Keep it unless the criteria above show one of the others fits better. \\
    \{\% endif \%\} \\

    You MUST output one of the exact taxonomy paths listed above, copied verbatim. Do NOT output a partial path, keywords, descriptions, or any other text --- output the complete path through all levels, separated by ', '. \\
    Example: Level 1 class, Level 2 class, ...
    \end{promptbox}
    \phantomcaption
    \label{subfig:appendix_inference_path_prompt}
    \end{subfigure}

    \caption{Inference prompts. (a) Top-down level selection, one call per level. (b) Selection over full root-to-leaf paths, also used for the final call and disambiguation.}
    \label{fig:appendix_inference_prompts}
\end{figure*}

\begin{table*}[t]
\centering
\small
\begin{tabularx}{\textwidth}{l X}
\toprule
\textbf{Class name} & \textbf{Profile} \\ \midrule

\rowcolor{gray!15} \multicolumn{2}{l}{\textbf{Layer 1}} \\ \midrule
\textbf{biochemistry} & - Biomedical research article domains\newline - Molecular biology, enzymology, blotting methods, metabolism, PCR, immunology, genetics, cell biology \\ \addlinespace
\textbf{medical science} & - Biomedical research article topics\newline - Diseases, disorders, and health-related research subcategories \\ \midrule
\rowcolor{gray!15} \multicolumn{2}{l}{\textbf{Layer 2}} \\ \midrule
\textbf{molecular biology} & Research articles and reviews on molecular biology, genetics, and biotechnology methods for detecting, characterizing, or manipulating biological targets. Includes DNA/RNA probes, molecular beacons, PCR/genotyping, omics, protein structures, viral and plant-pathogen biology, insecticide-resistance mutations, transplant biomarkers, and cancer molecular subtypes or prognostic markers. Typically uses lab assays, sequencing, crystal structures, or systems-biology analysis. Excludes purely clinical case reports or broad ecological studies without a strong molecular/biochemical focus. \\ \addlinespace
\textbf{northern blotting} & Research articles on molecular and cellular biology that profile gene, mRNA, or protein expression and function in specific tissues, cell lines, or developmental stages, using methods like RT-PCR, Northern blotting, in situ hybridization, immunohistochemistry, luciferase assays, microarrays, SAGE, and activity assays. They focus on cloning isoforms, transcriptional regulation, differentiation, immunity, and pathology. Distinct from general clinical or purely biochemical papers, and from broad genomics, by their tissue-specific expression mapping and mechanistic validation. \\ \addlinespace
\textbf{sprains and strains} & Occupational and sports-medicine studies of injury risk, prevention, and rehabilitation in physically active populations. Members measure or compare sprains, strains, ankle instability, hamstring injury, and similar musculoskeletal problems in fire fighters, soldiers, athletes, children using mobility aids, or workers. Typical methods are cohort studies, randomized trials, surveillance, and retrospective injury analyses. Distinguish from general orthopedics or pain papers: these center on exposure-linked injury incidence, fitness/function metrics, and return-to-duty/return-to-sport outcomes. \\ \addlinespace
\textbf{sports injuries} & Sports injury and injury-prevention research in athletes and active populations, especially epidemiologic studies, clinical reviews, imaging evaluations, and intervention trials. Covers emergency presentations, hospitalisations, sprains and strains, ligamentous injuries, dislocations, ankle instability, hand/wrist/foot trauma, overuse versus traumatic injuries, seasonal or competition-related risk, rehabilitation, return to play, and prevention programs. Not general trauma overall, not non-sports illness, and not unrelated public-health injury surveys except when explicitly focused on sports or athletes. \\ \bottomrule
\end{tabularx}
\caption{Class profile examples (WOS), generated with GPT-5.4-mini at $m=10$. Leaf profiles are one compact text; parent profiles are two bullets synthesised from their children.}
\label{table:profiles_wos}
\end{table*}

\begin{table*}[t]
\centering
\small
\begin{tabularx}{\textwidth}{l X}
\toprule
\textbf{Class name} & \textbf{Profile} \\ \midrule

\rowcolor{gray!15} \multicolumn{2}{l}{\textbf{Layer 1}} \\ \midrule
\textbf{agent} & - biographical, fictional, organizational, and sports-related encyclopedia entries\newline - people, teams, institutions, media outlets, competitions, and character groups \\ \midrule
\rowcolor{gray!15} \multicolumn{2}{l}{\textbf{Layer 2}} \\ \midrule
\textbf{person} & - biographical encyclopedia entries for notable people in public, professional, and cultural roles\newline - judges, business people, beauty queens, models, ambassadors, economists, philosophers, monarchs, architects, office holders, military persons, astronauts, journalists, chefs, nobles, Playboy Playmates, religious figures, engineers, and horse trainers \\ \addlinespace
\textbf{politician} & - political officeholder biographies\newline - congressmen, governors, members of parliament, presidents, prime ministers, mayors, senators \\ \midrule
\rowcolor{gray!15} \multicolumn{2}{l}{\textbf{Layer 3}} \\ \midrule
\textbf{office holder} & People who are politicians and officeholders, usually 19th--20th century or modern, with careers in municipal, provincial/state, national, or party leadership: senators, premiers, presidents, ministers, councillors, MLAs, MPs, mayors, commissioners, and party leaders. They are often identified by constituency, riding, cabinet posts, elections, and legislative committees. Distinguish them from diplomats, academics, clergy, businessmen, and administrators: the core is elected or partisan public office, not foreign service, education, religion, or private enterprise. \\ \addlinespace
\textbf{member of parliament} & Elected legislative politicians and parliamentarians in Westminster-style systems: MPs, members of national, provincial or territorial assemblies, and occasional speakers, typically tied to named parties such as Labour, Liberal, Conservative/Progressive Conservative, Social Credit, Green, SNP, or regional parties, and described by riding/constituency, election year, seat changes, front bench/whip/speaker roles, and defeats or retirements. Not political activists, businessmen, or other public figures unless the document is chiefly about elected parliamentary office and elections. \\ \bottomrule
\end{tabularx}
\caption{Class profile examples (DBpedia), generated with GPT-5.4-mini at $m=10$.}
\label{table:profiles_dbpedia}
\end{table*}

\begin{table*}[t]
\centering
\small
\begin{tabularx}{\textwidth}{l X}
\toprule
\textbf{Class name} & \textbf{Profile} \\ \midrule

\rowcolor{gray!15} \multicolumn{2}{l}{\textbf{Layer 1}} \\ \midrule
\textbf{toys games} & - Toys and games product categories\newline - Puzzles, tabletop games, arts and crafts, action figures, dolls and accessories, baby and toddler toys, learning toys, ride-ons, plush toys, dress-up pretend play, kids electronics, novelty toys, building toys, outdoor play, collectible toys, hobby kits, and vehicle toys \\ \midrule
\rowcolor{gray!15} \multicolumn{2}{l}{\textbf{Layer 2}} \\ \midrule
\textbf{hobbies} & - hobby toys, model kits, and collectible playsets\newline - model building kits tools, rockets, radio control, scaled model vehicles, trains accessories, slot cars, coin collecting \\ \addlinespace
\textbf{vehicles remote control} & - children's vehicle and train toy products\newline - play vehicles, play trains railway sets, vehicle playsets, die cast vehicles \\ \midrule
\rowcolor{gray!15} \multicolumn{2}{l}{\textbf{Layer 3}} \\ \midrule
\textbf{trains accessories} & Consumer reviews of toy train sets and accessories, especially battery-operated Christmas/around-the-tree Lionel Polar Express and other model railway playsets for children. Typical terms: track, rails, cars, engine, whistle, bell, remote, transformer, switch actuator, batteries, derailment, connecting cars, plastic pieces, G-gauge/O gauge. Often mentions kids, grandkids, tree, and quality/fit issues. Distinct from books, puzzles, and generic toys by its railroading-specific hardware and play-set vocabulary. \\ \addlinespace
\textbf{play trains railway sets} & Childrens' Thomas \& Friends wooden railway items: engines, diesels, rolling stock and accessories like cranes, tunnels, trucks and docks pieces for the Island of Sodor set. These are toy train characters and playset parts, often named by specific engines such as Bill, Ben, Salty, Mavis, Toby. Not generic toys or unrelated accessories like ukulele hangers; the category is about Thomas-branded railway vehicles and trackside add-ons for building and playing with a wooden train collection. \\ \bottomrule
\end{tabularx}
\caption{Class profile examples (Amazon), generated with GPT-5.4-mini at $m=10$.}
\label{table:profiles_amazon}
\end{table*}

\begin{table*}[t]
\centering
\small
\begin{tabularx}{\textwidth}{X}
\toprule
\textbf{Confusion direction \& Disambiguation rule} \\ \midrule

\rowcolor{gray!15} \textbf{WOS} \\ \midrule
$\mathbf{rule}$\textbf{(molecular biology, northern blotting)} \quad $\mathrm{rate}_{\text{northern blotting} \rightarrow \text{molecular biology}} = 0.20$ \\
\nopagebreak \vspace{-0.2cm}
\small northern blotting papers primarily map where a gene, mRNA, or protein is expressed in a specific tissue, cell type, or developmental stage and then validate function with assays like RT-PCR, Northern blotting, in situ hybridization, immunohistochemistry, luciferase reporter assays, or activity tests, whereas molecular biology papers more often use molecular methods to detect, characterize, genotype, manipulate, or structurally analyze biological targets. northern blotting usually centers on tissue-specific expression patterns and mechanistic regulation of differentiation, immunity, or pathology, whereas molecular biology often focuses on probes, molecular beacons, PCR/genotyping, sequencing, omics, crystal structures, or mutation status as the main object of study. northern blotting commonly reports expression localization in organs such as intestine, retina, brain, seeds, or myofibroblasts and verifies transcript/protein changes across developmental or disease states, whereas molecular biology more often covers biomarkers, viral or plant-pathogen biology, insecticide-resistance mutations, transplant markers, or cancer molecular subtypes. northern blotting documents are typically reductionist cell/tissue expression studies with functional validation, whereas molecular biology documents are broader molecular biology or biotechnology studies aimed at classification, detection, or molecular characterization. \\ \addlinespace

$\mathbf{rule}$\textbf{(sports injuries, sprains and strains)} \quad $\mathrm{rate}_{\text{sprains and strains} \rightarrow \text{sports injuries}} = 0.50$ \\
\nopagebreak \vspace{-0.2cm}
\small sprains and strains is mainly occupational and sports-medicine injury-risk research in physically active groups such as fire fighters, soldiers, athletes, or children using mobility aids, whereas sports injuries is broader sports-injury and prevention research centered on athletes, rehab, and return-to-play. sprains and strains commonly uses cohort, surveillance, retrospective, or randomized designs to link exposure or fitness measures like comprehensive fitness, somatotypes, or training load to sprains, strains, and other musculoskeletal injury incidence, whereas sports injuries more often emphasizes clinical trials, reviews, imaging, and treatment-focused studies of ankle instability, ligament injuries, and rehabilitation. sprains and strains documents often ask who is at higher injury risk in a specific duty or training population and track fit-for-duty or return-to-duty outcomes, whereas sports injuries documents more often ask how to manage, diagnose, or prevent a sports injury after it occurs and focus on return to play. sprains and strains also includes non-athlete occupational and assistive-device populations and exposure-based injury surveillance, whereas sports injuries stays more tightly on athletes, sports competition, emergency presentations, and sports-specific clinical management. \\ \addlinespace

\rowcolor{gray!15} \textbf{DBpedia} \\ \midrule
$\mathbf{rule}$\textbf{(office holder, member of parliament)} \quad $\mathrm{rate}_{\text{member of parliament} \rightarrow \text{office holder}} = 0.20$ \\
\nopagebreak \vspace{-0.2cm}
\small member of parliament is mainly about Westminster-style elected MPs and parliamentarians identified by constituency/riding, election year, seat changes, and roles like committee member, whip, front bench, or Speaker, whereas office holder also includes a broader mix of politicians and officeholders such as senators, premiers, mayors, councillors, party leaders, and commissioners. member of parliament documents usually center on House/assembly membership and election outcomes like winning, losing, or retiring a seat, whereas office holder more often records longer public-office careers across municipal, provincial/state, national, or party posts. member of parliament is tightly tied to named parties in parliamentary contests, whereas office holder can feature politicians alongside diplomats, clergy, businessmen, or administrators when the core biography is officeholding rather than private enterprise or non-political work. member of parliament emphasizes constituency representation in Westminster systems, whereas office holder includes both constituency politicians and broader governmental or civic officeholders with cabinet, commission, or Senate service. \\ \addlinespace

\rowcolor{gray!15} \textbf{Amazon} \\ \midrule
$\mathbf{rule}$\textbf{(play trains railway sets, trains accessories)} \quad $\mathrm{rate}_{\text{trains accessories} \rightarrow \text{play trains railway sets}} = 0.50$ \\
\nopagebreak \vspace{-0.2cm}
\small trains accessories is about battery-operated Lionel/Polar Express-style train sets with rails, engines, cars, remote controls, transformers, whistles, bells, batteries, derailments, and around-the-tree Christmas layouts, whereas play trains railway sets is about Thomas \& Friends wooden railway engines and accessories like cranes, tunnels, trucks, and docks for the Island of Sodor. trains accessories reviews talk about track snapping together, cars staying hooked, switch actuators, and O-gauge/G-gauge hardware, whereas play trains railway sets reviews talk about named wooden characters such as Bill, Ben, Salty, Mavis, and Toby and add-on playset pieces. trains accessories commonly mentions kids, grandkids, Christmas, and plastic parts that fit poorly or fall off the track, whereas play trains railway sets centers on wooden train collections and Thomas-branded vehicles rather than powered track systems. trains accessories documents focus on operating features like whistle, bell, direction changes, and dead batteries, whereas play trains railway sets documents focus on compatible engines and scenery pieces for building and playing on a wooden railway set. \\ \bottomrule

\end{tabularx}
\caption{Disambiguation rule examples, one per confused pair, for the classes discussed in Sections~\ref{sec:observation} and~\ref{subsec:directional}. $\mathrm{rule}(c^{\prime},c)$ tells $c^{\prime}$, the class that absorbed $c$, apart from $c$ itself, and $\mathrm{rate}_{c \rightarrow c^{\prime}}$ is the directional confusion measured on the reference set.}
\label{table:disambiguation_rules}
\end{table*}

\end{document}